\documentclass{article}

\usepackage{arxiv}

\usepackage[utf8]{inputenc} 
\usepackage[T1]{fontenc}    
\usepackage{times}
\usepackage{latexsym}
\usepackage{url}            
\usepackage{booktabs}       
\usepackage{amsfonts}       
\usepackage{amsmath}
\usepackage{nicefrac}       
\usepackage{microtype}      
\usepackage{fancyhdr}       
\usepackage{graphicx}       
\usepackage{etoolbox}
\usepackage{multirow}
\usepackage{makecell}
\usepackage[most]{tcolorbox}
\usepackage{listings}
\usepackage{enumitem}
\usepackage[round]{natbib}  
\usepackage[font=small,labelfont=bf,skip=6pt]{caption}

\usepackage{xspace}
\usepackage{xcolor}
\usepackage{pifont}
\usepackage{amssymb}
\usepackage[nointegrals]{wasysym}
\definecolor{seagreen}{rgb}{0.18,0.55,0.34}
\definecolor{eqred}{HTML}{B23A48}
\definecolor{eqamber}{HTML}{B5651D}
\definecolor{eqblue}{HTML}{2C6E9B}

\newcommand{\evidencequest}{\emph{EvidenceQuest}\xspace}

\newcommand{\yes}{\textcolor{seagreen}{\ding{51}}}
\newcommand{\no}{\textcolor{eqred}{\ding{55}}}
\newcommand{\partly}{\textcolor{eqamber}{$\LEFTcircle$}}
\newcommand{\na}{\textcolor{gray}{--}}

\newcommand{\tool}[1]{\texttt{#1}}

\newcommand{\pp}{\,pp\xspace}

\usepackage{hyperref}       
\definecolor{darkblue}{rgb}{0, 0, 0.5}
\hypersetup{colorlinks=true, citecolor=darkblue, linkcolor=darkblue, urlcolor=darkblue}

\newcommand{\redact}[1]{#1}

\makeatletter
\renewenvironment{table}{\@float{table}}{\end@float}
\renewenvironment{table*}{\@float{table}}{\end@float}
\renewenvironment{figure*}{\@float{figure}}{\end@float}
\makeatother

\newcommand{\repoicon}[3][1.6ex]{%
  \raisebox{\dimexpr-0.5\height+0.2em\relax}{%
    \href{#3}{\includegraphics[height=#1]{#2}}}}

\newcommand{\evidencequestlinks}{%
  \repoicon{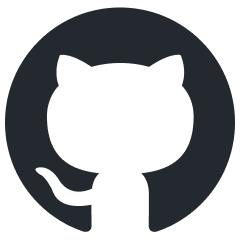}{https://github.com/Polygl0t/EvidenceQuest}%
  \hspace{0.5em}Polygl0t/EvidenceQuest\hspace{0.5em}%
  \repoicon[1.9ex]{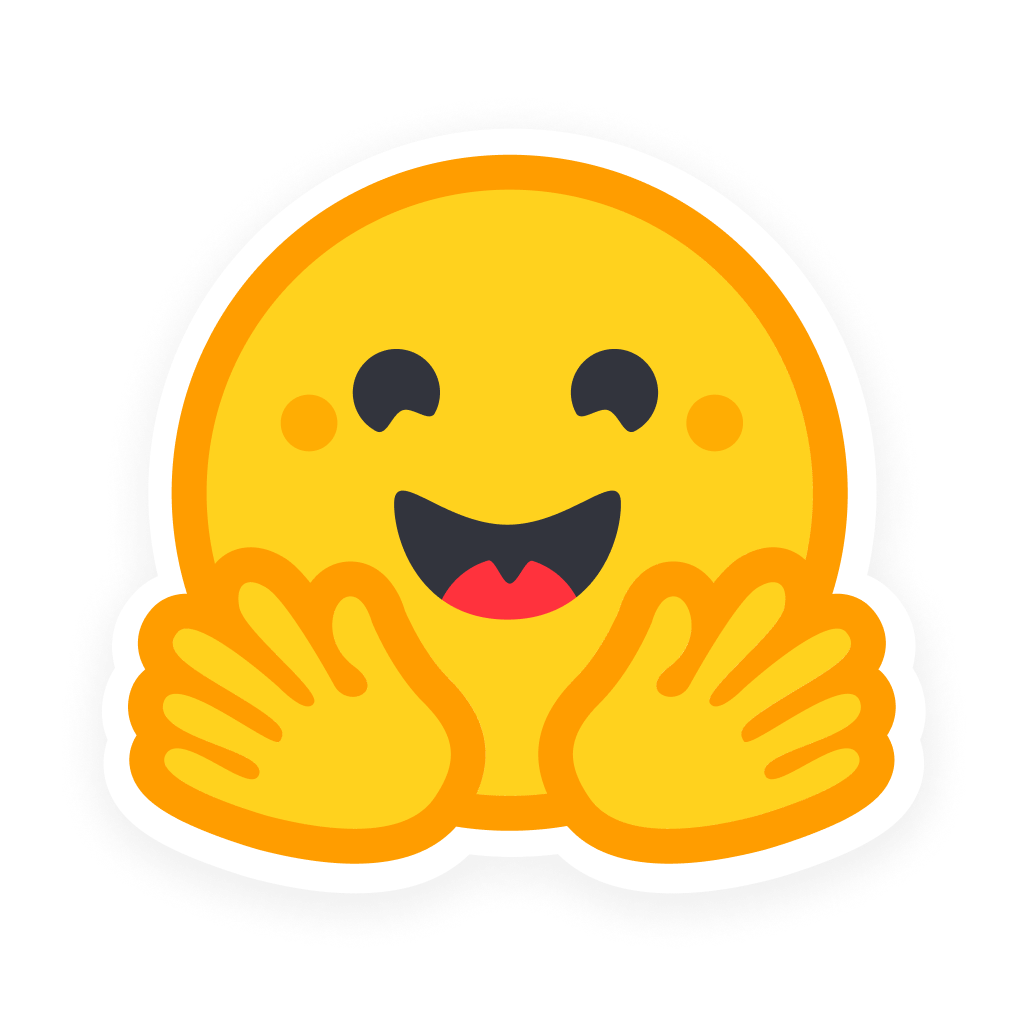}%
    {https://huggingface.co/datasets/Polygl0t/EvidenceQuest}}

\newcommand{\eqmark}{%
  \raisebox{-0.18em}{\includegraphics[height=1.1em]{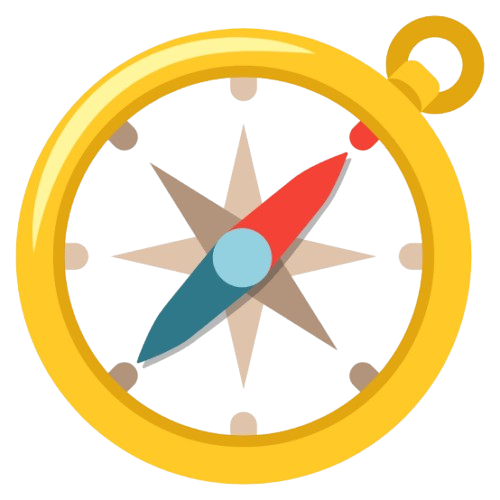}}}

\title{EvidenceQuest~\eqmark{}\\[2pt] A Woven, Deterministically Graded Benchmark for Reproducible Evaluations of Web Agents}

\author{
  Nicholas Kluge Corr\^ea\textsuperscript{1,2,3} \qquad
  Anna H\"opfner\textsuperscript{2,3} \qquad
  Aniket Sen\textsuperscript{3} \\[4pt]
  \normalfont\textsuperscript{1}Lamarr Institute for Machine Learning and Artificial Intelligence \\
  \normalfont\textsuperscript{2}Bonn-Aachen International Center for Information Technology \\
  \normalfont\textsuperscript{3}Rheinische Friedrich-Wilhelms-Universit\"at Bonn \\[4pt]
  \normalfont\small\evidencequestlinks
}

\begin{document}
\maketitle

\begin{abstract}
Benchmarks for tool-using agents should measure task performance, not fact recall, lenient grading, or luck with a working search engine. We introduce \evidencequest, a benchmark of 120 Brazilian Portuguese web-agent tasks built around four requirements: \emph{capability isolation}, \emph{evaluation verifiability}, \emph{grader reliability}, and \emph{environmental reproducibility}. Tasks are \emph{woven} from chains of evidence in long-lived public sources and filtered with closed-book probes; numeric answers are scored by a typed, deterministic grader without an LLM judge (human review upheld 357 of 360 audited verdicts); and a frozen snapshot serves all tools offline, so tool responses are deterministic. Across 26 models, scores range from 0\% to 99.2\%, while five frontier models without tools solve 5.0\% of attempts. Local and live scores correlate at $r=0.99$, yet live search endpoints can substantially affect performance (degraded in five of ten live runs, costing one model up to 15 points), making live results less reliable and reproducible. Enabling reasoning lowers accuracy or leaves it unchanged in eleven of thirteen model pairs, mostly through steps that end without an executable action under our code-action format. We release the tasks, harness, snapshot, and all traces for community use and further development.
\end{abstract}


\section{Introduction}
\label{sec:intro}

Language models are increasingly evaluated as \emph{agents}: systems that plan, call tools, read what the tools return and act again. Evaluating such systems is harder than evaluating a model in isolation, because the score now depends on the task, the scoring mechanism and the environment in which the agent runs, and each of these can fail without notice \citep{zhu2025abc}. A benchmark number is then easy to produce and hard to interpret.

\begin{figure*}[t]
\centering
\includegraphics[width=\textwidth]{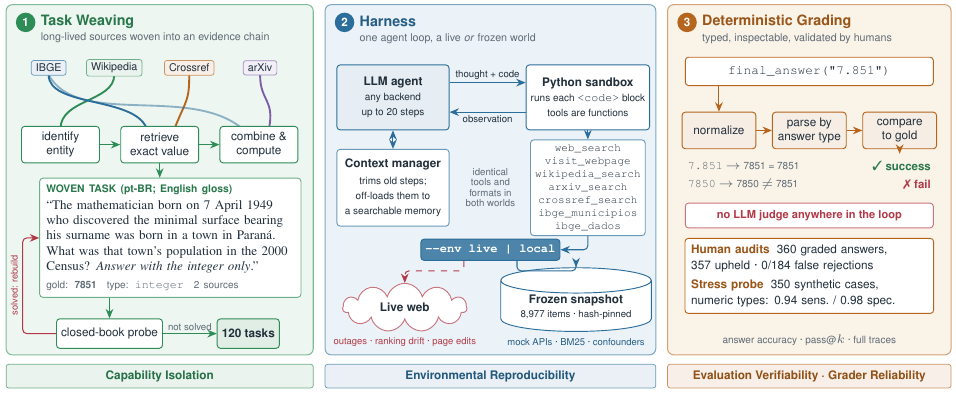}
\caption{Overview of \evidencequest. (1)~Tasks are \emph{woven}: facts from long-lived public sources are chained so that each hop feeds the next, and a task enters the benchmark only if a frontier model probe fail it without tools. (2)~One agent loop runs against either the live web or a frozen snapshot that serves the same tools in the same formats. (3)~A typed, deterministic grader scores the final answer; its verdicts were audited by human reviewers and stress-tested on synthetic cases.}
\label{fig:overview}
\end{figure*}

We see four recurring problems. First, many tasks that are meant to require tools can be answered from parametric memory: models without tools answer questions categorized as requiring web browsing \citep{mialon2024gaia}, and contamination grows with every model generation \citep{sainz2023contamination}. Second, outcomes are often decided by an LLM judge, which inherits positional and self-preference biases \citep{wang2024notfair,panickssery2024selfpreference}, disagrees with humans in ways that aggregate agreement hides \citep{thakur2024judging}, and ties every reported number to a commercial model version that will eventually be retired. Third, the scoring mechanism itself is rarely validated: authors verify their \emph{data}, but seldom report how often the \emph{grader} accepts a wrong answer or rejects a correct one. Fourth, agents are evaluated on the live web, through search APIs whose availability, ranking and cost change over time, so that part of every score reflects infrastructure and not the model.

These problems share a consequence, which we take as our guiding principle:

\begin{quote}
\emph{A benchmark should measure an agent's ability to perform a task, rather than inadvertently measure its ability to recall information, exploit evaluator weaknesses, or operate under favorable infrastructure conditions.}
\end{quote}

\noindent We turn the principle into four criteria that a benchmark can be checked against:

\begin{enumerate}[leftmargin=*,itemsep=1pt,topsep=3pt]
\item \textbf{Capability Isolation.} Does the benchmark measure agentic capabilities, or can its tasks be solved from parametric knowledge without meaningful tool use?
\item \textbf{Evaluation Verifiability.} Are outcomes decided by deterministic, inspectable criteria, or by potentially inconsistent LLM judges?
\item \textbf{Grader Reliability.} Has it been shown that the evaluation mechanism separates successful from unsuccessful completions?
\item \textbf{Environmental Reproducibility.} Are results attributable to the model, or confounded by external services, API availability and search infrastructure?
\end{enumerate}

We introduce \evidencequest (Figure~\ref{fig:overview}), a benchmark of 120 tasks in Brazilian Portuguese (pt-BR) designed to satisfy all four. Its tasks are built with \textbf{Task Weaving}, a construction method that starts from long-lived, citable sources, chains their facts into multi-hop retrieval and arithmetic, and keeps a task only if a frontier model fails in a closed-book probe. Its answers are scored by a \textbf{typed, deterministic grader} whose error rates we measured with two human audits (360 graded answers) and a 350-case synthetic probe. Its harness can run every task against a \textbf{frozen local snapshot} of the sources, which removes the live web from the measurement and lets us tell a broken environment from a weak model.

Our contributions are: (i)~the four criteria, and an analysis of eighteen recent benchmarks against them (\S\ref{sec:related}); (ii)~the benchmark, its construction method and its validated grader (\S\ref{sec:method}); (iii)~a harness with a deterministic offline environment, released with the snapshot (\S\ref{sec:harness}); and (iv)~an evaluation of 26 models with closed-book, live-versus-local, reasoning and repeated-attempt studies, whose failure analyses are of independent interest for agent evaluation (\S\ref{sec:results}).

\section{Related Work}
\label{sec:related}

We review four representative benchmarks in detail and summarize twelve more in Table~\ref{tab:criteria}, together with two that already freeze their environment; Appendix~\ref{app:related} justifies each entry.

\begin{table}[t]
\centering
\footnotesize
\setlength{\tabcolsep}{3pt}
\begin{tabular}{@{}lcccc@{}}
\toprule
\textbf{Benchmark} & \textbf{CI} & \textbf{EV} & \textbf{GR} & \textbf{ER} \\
\midrule
GAIA \citep{mialon2024gaia}                       & \no     & \yes    & \no     & \no \\
GAIA-v2-LILT \citep{kim2026gaia}                  & \no     & \yes    & \no     & \no \\
BrowseComp \citep{wei2025browsecomp}              & \yes    & \no     & \no     & \no \\
BrowseComp-ZH \citep{zhou2025browsecompzh}        & \yes    & \no     & \no     & \no \\
MARCA \citep{almeida2026marca}                    & \no     & \no     & \no     & \no \\
LiveNewsBench \citep{zhang2026livenewsbench}      & \partly & \no     & \no     & \no \\
K-BrowseComp \citep{lee2026kbrowsecomp}           & \no     & \no     & \no     & \no \\
HyperBrowseComp \citep{aji2026hyperbrowsecomp}    & \partly & \no     & \no     & \no \\
EvoBrowseComp \citep{wang2026evobrowsecomp}       & \na     & \no     & \na     & \no \\
SealQA \citep{pham2026sealqa}                     & \no     & \no     & \no     & \no \\
InfoDeepSeek \citep{xi2025infodeepseek}           & \na     & \no     & \na     & \no \\
WideSearch \citep{wong2026widesearch}             & \no     & \partly & \no     & \no \\
Mind2Web~2 \citep{gou2025mind2web2}               & \na     & \no     & \no     & \no \\
DeepResearch Bench \citep{du2026deepresearchbench}& \no     & \no     & \partly & \no \\
DeepResearch Bench II \citep{li2026deepresearchbench2} & \na & \no    & \no     & \no \\
CompareDR \citep{wu2026comparedr}                 & \na     & \no     & \partly & \no \\
\midrule
WebArena \citep{zhou2024webarena}                 & \na     & \partly & \no     & \yes \\
BrowseComp-Plus \citep{chen2026browsecompplus}    & \no     & \no     & \no     & \yes \\
\midrule
\textbf{\evidencequest (ours)}                    & \yes    & \yes    & \yes    & \yes \\
\bottomrule
\end{tabular}
\caption{Representative agent benchmarks against our four criteria: capability isolation (\textbf{CI}: tool dependence is \emph{measured} with a closed-book condition), evaluation verifiability (\textbf{EV}: outcomes are decided deterministically, without an LLM judge), grader reliability (\textbf{GR}: false-accept and false-reject rates of the scoring mechanism are reported), and environmental reproducibility (\textbf{ER}: the evaluation environment is frozen). \yes~addressed, \partly~partially addressed, \no~not addressed, \na~not assessed. The marks reflect our reading of each paper; Appendix~\ref{app:related} gives the justification per benchmark.}
\label{tab:criteria}
\end{table}

\paragraph{Capability Isolation.} GAIA \citep{mialon2024gaia} states that a task may be solved through different combinations of capabilities and does not benchmark tool use at a fine grain; its authors observe that models without tools sometimes answer questions that nominally require browsing, and attribute this to memorization. MARCA \citep{almeida2026marca} asks questions that favor web search but reports no closed-book condition, and GAIA-v2-LILT \citep{kim2026gaia} lists the lack of baseline agent testing, which would detect models bypassing tools through memorized data, among its limitations. LiveNewsBench \citep{zhang2026livenewsbench} comes closest to measuring tool dependence: its questions postdate training cutoffs, and disabling search lowers accuracy by 17 to 74.5 points. Its guarantee is nevertheless statistical and decays with every new model, since freshness is fixed by the release date. BrowseComp \citep{wei2025browsecomp} and BrowseComp-ZH \citep{zhou2025browsecompzh} do compare against models without browsing; HyperBrowseComp \citep{aji2026hyperbrowsecomp} uses only a heuristic no-internet pass, and K-BrowseComp \citep{lee2026kbrowsecomp} omits the condition. We argue that a benchmark should not assume that its tasks require agentic behavior; it should test it, and keep testing as models change.

\paragraph{Evaluation Verifiability.} GAIA and GAIA-v2-LILT score by exact match. Most later benchmarks use an LLM judge instead: MARCA's judge decides each item of a manually written checklist, LiveNewsBench, SealQA \citep{pham2026sealqa} and the BrowseComp family grade short answers with a model, typically with the SimpleQA prompt \citep{wei2024simpleqa}, and report-generation benchmarks score with rubric- or agent-based judges \citep{du2026deepresearchbench,li2026deepresearchbench2,gou2025mind2web2,wu2026comparedr}. Checklists and rubrics make the judgment more interpretable, but the score still rests on a model output that cannot be re-derived by inspection, and on pinned judge versions with scheduled shutdown dates.

\paragraph{Grader Reliability.} Validating the benchmark data is not the same as validating the grader that scores agents on that data. GAIA-v2-LILT audits its tasks with deterministic filters, LLM judges and two layers of human review, and LiveNewsBench reports an independent re-verification of 100 annotations; both validate tasks, not scoring. Where grader validation exists, it is an aggregate agreement figure \citep{du2026deepresearchbench}, in one case on 80 samples \citep{wu2026comparedr}. We found no benchmark in Table~\ref{tab:criteria} that reports false-accept and false-reject rates for its final scoring mechanism, or that tests it on paraphrased correct answers and plausible wrong ones.

\paragraph{Environmental Reproducibility.} The first sixteen benchmarks of Table~\ref{tab:criteria} evaluate against live services. GAIA's authors call their plugin results an oracle estimate that is not easily reproducible; MARCA depends on a paid search and scraping API and on checklists computed at evaluation time; and LiveNewsBench notes that its results through official search APIs are ``not a fair, controlled comparison.'' Frozen environments are not new: WebArena self-hosts its websites \citep{zhou2024webarena} and BrowseComp-Plus fixes the retrieval corpus of BrowseComp \citep{chen2026browsecompplus}, although both keep a model in their scoring. \evidencequest applies the idea to a heterogeneous tool chain (search, page fetching and four structured APIs), pairs it with a live counterpart, and combines it with deterministic grading and measured tool dependence.

\section{Building EvidenceQuest}
\label{sec:method}

\evidencequest contains 120 tasks, each a question in pt-BR with a single numeric answer. We describe its construction along the four criteria.

\subsection{Capability Isolation: Task Weaving}
\label{sec:weaving}

An agentic task should require a loop of perception, reasoning and action. \textbf{Task Weaving} builds such tasks under three invariants. \emph{Evidence first}: a task starts from a source that a reviewer can cite and re-check. \emph{A chain, not a lookup}: by design, no single source page states the answer, and each hop produces the input of the next (\S\ref{sec:livelocal} reports a shortcut that the live web offered). \emph{Provenance travels with the task}: every task carries a \tool{sources} list with one URL and one note per hop (2--8 per task), which is never shown to the agent.

Authors combine five techniques: \textsc{multi-hop-retrieval}, \textsc{filter-and-intersect} (identify an entity by ranking or filtering a table), \textsc{temporal-snapshot} (a value tied to a date or census), \textsc{extract-obscure-fact} and \textsc{retrieve-calculate} (combine retrieved values in an arithmetic expression). The resulting tasks fall into six families. Three ask for one value behind an identification step: a person's birthplace (A), the municipality of a landmark (B), or the top of a ranking over a statistical table (C). Three combine two or three retrieved operands in an expression: population and area (D), bibliographic fields (E), and municipal GDP components (F). Appendix~\ref{app:weaving} gives examples.

\paragraph{Sources.} All evidence comes from four families: the Brazilian statistics agency IBGE (62\% of source entries), Portuguese Wikipedia (30\%), Crossref (8\%) and arXiv ($<$1\%). They are public, archival and unlikely to disappear, which keeps the tasks verifiable for years. The same properties make them part of every training corpus, so we cannot assume that any fact is unknown to a model.

\paragraph{Measure, remove, rebuild.} Our first tasks imitated SimpleQA \citep{wei2024simpleqa}, with obscure facts drawn mostly from Wikipedia, and frontier models answered almost 90\% of them without tools: obscurity alone is a poor guide. We therefore adopted a loop. Each candidate task is probed closed-book on a frontier model--in this case, DeepSeek-V4.1-Flash \citep{deepseek2026v41flash}--with at least two attempts; a task solved once is rejected and rebuilt in a harder form. Twelve authoring rules distilled from these rounds (Appendix~\ref{app:weaving}) raise the cost of recall: never state a value or name an entity that the answer depends on, treat headline census figures and municipal areas as memorized, prefer non-headline variables with large value spaces, join facts from domains that are not stored together, and make every expression depend on each operand. The rules lower the odds of a leak without ruling it out, which is why we report closed-book results (\S\ref{sec:closedbook}).

\subsection{Evaluation Verifiability}
\label{sec:verifiability}

Every prompt ends with an explicit format instruction, in the spirit of the verifiable instructions of IFEval \citep{zhou2023ifeval}, for example: ``\emph{Answer only with the integer number of inhabitants, without a thousands separator and without other words.}'' The expected outcome is therefore a single short value, and scoring needs no interpretation.

The grader is a pure function of the agent's final answer and the task's answer specification (a type, and optionally aliases, units and tolerances). It normalizes case, accents, whitespace and numeric separators under pt-BR conventions, parses the answer according to its type, and compares it with the gold value; it never matches substrings, rejects answers that contain more than one independent number, and applies no tolerance on the released tasks: the representation may vary, but a float must have the precision that the prompt requests. No model is involved, so every verdict can be recomputed from the stored traces. Verifiability also covers the ground truth: because each hop has a recorded source that the harness's own tools can reach, a human or an agent can re-derive any gold answer.

\subsection{Grader Reliability}
\label{sec:grader}

A deterministic grader is reproducible, but only useful if it is also correct. We address this from both sides: tasks are written so that the answer has one canonical form, and the grader was validated empirically.

\paragraph{Human audits.} We audited the grader twice. The first audit sampled 300 submitted answers from ten open-weight models on an earlier task revision, 150 graded \emph{success} and 150 graded \emph{fail}. Two reviewers independently checked the sources and the verdict of each; a third adjudicated. They agreed on 299 samples (Gwet's AC1 $=0.997$; \citealp{gwet2008ac1}) and upheld 297 verdicts (0.990; 95\% Wilson interval 0.971--0.997; \citealp{wilson1927interval}): all 150 rejections and 147 acceptances. The three overturned acceptances had one cause, a harness bug that recorded \emph{success} when an agent submitted an empty answer; the audit also exposed one gold answer that its sources did not support. Both were fixed. The second audit checks the final pipeline: 60 attempts from the runs of Table~\ref{tab:leaderboard}, half from API models, stratified over submitted answers, answers elicited at the step limit and attempts without an answer. Both reviewers upheld all 60 verdicts (26 acceptances, 34 rejections). Since both samples are stratified by verdict, these rates are conditional on the verdict and do not estimate agreement under the natural mix of outcomes (Appendix~\ref{app:grader}).

\paragraph{Synthetic probe.} To isolate the grader from models and tasks, we wrote 350 cases, 50 for each of the seven answer types that the grader implements: 25 correct answers in a legitimate surface form and 25 near misses. The grader rejected 174 of 175 wrong answers. For the two numeric types, sensitivity is 0.94 and specificity 0.98; for the five textual types, 0.84 and 1.00. Almost all errors are correct answers refused because of formatting (a trailing qualifier, a bulleted list), so reported accuracies are, if anything, lower bounds. These results are the reason why the released tasks are numeric: numeric answers vary only in representation, which a parser can model, whereas textual answers vary in ways that need judgment (Appendix~\ref{app:grader}).

\subsection{Environmental Reproducibility}
\label{sec:environment}

\paragraph{The search backend is a confounder.} In an early experiment one model ran 100 tasks twice, changing only the search provider: accuracy was 75\% with the free DuckDuckGo backend and 90\% with Google through a paid API, and 29\% of DuckDuckGo searches returned nothing, against 1\% (Appendix~\ref{app:environment}). A paid API would make participation depend on budget. We first hardened the free path, with a Wikipedia tool that recovers from near-miss titles and structured tools for IBGE, Crossref and arXiv, so that every task can be solved without general web search; this reduced the dependence on the search engine but could not remove it.

\paragraph{A frozen snapshot.} We therefore froze the environment. In local mode, every tool that touches the network is answered by a mock API server from a versioned snapshot (8,977 items, built on 2026-11-06). The snapshot holds the gold sources of every task, 5--10 near-miss confounders per source, and the relevant IBGE tables in full for all 5,570 municipalities. The server never sees a task identifier; exact keys such as URLs and DOIs are canonicalised and looked up, and free-text queries are ranked with BM25 \citep{robertson2009bm25} under a fixed tokenizer and tie-breaking rule. Tool names, arguments, output formats and error messages are identical in both modes, and a verification command replays every source of every task through the standard tools with the network blocked. The snapshot is a closed world: a page outside it does not exist. We quantify what this changes in \S\ref{sec:livelocal}.

\subsection{The Harness}
\label{sec:harness}

The harness wraps a code-acting agent \citep{wang2024codeact} from \texttt{smolagents} \citep{roucher2025smolagents}: at each step the model writes a thought and a Python block, the block runs in a sandbox in which tools are functions, and the printed output becomes the next observation, for at most $N$ steps. Agents have seven retrieval tools (\tool{web\_search}, \tool{visit\_webpage}, \tool{wikipedia\_search}, \tool{arxiv\_search}, \tool{crossref\_search}, \tool{ibge\_municipios}, \tool{ibge\_dados}) and three tools that read stored outputs.

Two design goals shaped it. For \emph{reproducibility}, every run records the model and decoding configuration, the tool set, hashes of the dataset and the system prompt, the environment and the snapshot hash; a run cannot be resumed against a different snapshot, and full traces are kept for every step. For \emph{flexibility}, one command-line switch moves between the live and local environments, and others control the backend (API, Transformers or vLLM; \citealp{kwon2023vllm}), sampling, reasoning mode, planning, the tool set (down to a closed-book mode with no retrieval tools) and the context budget. Because multi-hop tasks fail when early evidence is evicted, the harness trims the context oldest-first while protecting the task and the latest steps, writes evicted messages to a memory file that the agent can search, and spills oversized tool outputs to files (Appendix~\ref{app:harness}).

\section{Experiments and Results}
\label{sec:results}

We report four studies on the same 120 tasks. The primary metric is \emph{answer accuracy}, the mean per-task success rate; with three attempts we also report pass@3 (solved at least once) and pass\textsuperscript{$\wedge$}3 (solved every time). Local tool responses are deterministic, so differences between repeated attempts come from generation (sampling under each backend's defaults) and not from the environment. Unless noted, agents have 20 steps, a planning step and the full tool set, and models use their default decoding parameters. Attempts are averaged per task before any comparison; paired comparisons use exact McNemar tests \citep{mcnemar1947test} with Holm correction \citep{holm1979simple}. Appendices~\ref{app:closedbook}--\ref{app:pass3} contain the complete tables.

\subsection{Main Results}
\label{sec:main}

\begin{table}[t]
\centering
\footnotesize\renewcommand{\arraystretch}{0.97}
\setlength{\tabcolsep}{3.6pt}
\begin{tabular}{@{}llrrrr@{}}
\toprule
\textbf{Model} & & \textbf{Acc.} & \textbf{P@3} & \textbf{P\textsuperscript{$\wedge$}3} & \textbf{CB} \\
\midrule
DeepSeek-V4.1-Flash      & A & 99.2 & 100.0 & 97.5 & 0.0 \\
Qwen3.8-27B              & O & 99.2 &  99.2 & 99.2 & \textit{0.0} \\
GLM-5.3-Flash            & A & 97.2 & 100.0 & 92.5 & -- \\
GPT-6-Luna               & A & 94.7 & 100.0 & 85.0 & 8.3 \\
Qwen3.6-35B-A3B          & O & 94.2 &  94.2 & 94.2 & \textit{0.0} \\
\midrule
Mistral-Small-1126       & A & 81.4 &  90.8 & 68.3 & \textit{0.0} \\
Qwen3.5-4B               & O & 78.3 &  78.3 & 78.3 & \textit{0.0} \\
Tucano3-35B-A3B-Think    & O & 76.7 &  77.5 & 75.8 & -- \\
S5-Nano                  & O & 75.0 &  76.7 & 74.2 & -- \\
Tucano3-35B-A3B-Instruct & O & 67.5 &  68.3 & 66.7 & -- \\
\midrule
GPT-5.4-Nano             & A & 53.6 &  86.7 & 22.5 & \textit{0.0} \\
LFM2.5-24B-A2B           & O & 48.6 &  49.2 & 48.3 & \textit{0.0} \\
\midrule
Tucano3-4B-Instruct      & O & 34.4 &  45.0 & 24.2 & -- \\
Qwen3-4B                 & O & 33.6 &  38.3 & 28.3 & \textit{0.0} \\
\midrule
Tucano3-4B-Think         & O & 21.1 &  30.8 & 11.7 & -- \\
Qwen3.5-2B               & O & 17.5 &  17.5 & 17.5 & -- \\
lumi-4B                  & O & 15.8 &  15.8 & 15.8 & -- \\
Qwen3-1.7B               & O & 12.5 &  18.3 &  8.3 & -- \\
\midrule
Tucano3-1.5B-Instruct    & O &  5.3 &   8.3 &  2.5 & -- \\
Qwen3.5-0.8B             & O &  5.0 &   5.0 &  5.0 & -- \\
Tucano3-1.5B-Think       & O &  3.6 &   7.5 &  0.8 & -- \\
AMALIA-9B-0626-DPO       & O &  1.7 &   3.3 &  0.0 & -- \\
Tucano3-0.5B-Instruct    & O &  0.8 &   1.7 &  0.0 & -- \\
Qwen3-0.6B               & O &  0.3 &   0.8 &  0.0 & -- \\
Tucano3-0.5B-Think       & O &  0.0 &   0.0 &  0.0 & -- \\
Gemma-3-Gaia-PT-BR-4B    & O &  0.0 &   0.0 &  0.0 & -- \\
\bottomrule
\end{tabular}
\caption{Main results in the local environment (120 tasks $\times$ 3 attempts; all values in \%). \textbf{Acc.}: answer accuracy, the mean per-task success rate. \textbf{P@3}: solved in at least one attempt. \textbf{P\textsuperscript{$\wedge$}3}: solved in all three. \textbf{CB}: closed-book accuracy on the final task file (italics: first round, on an earlier revision; ``--'': not run). A: API model; O: open-weight model served with vLLM. Rules separate the six tiers found by a paired task bootstrap.}
\label{tab:leaderboard}
\end{table}

Table~\ref{tab:leaderboard} shows 26 models, each attempting every task three times in the local environment (9,360 attempts): 21 open-weight models from 0.5B to 35B parameters and five API models from four providers. The open-weight pool covers Qwen3 \citep{yang2025qwen3}, Qwen3.5 \citep{qwen2026qwen35}, Qwen3.6 and Qwen3.8 \citep{qwen2026qwen38}, LFM2.5 \citep{liquid2026lfm25} and five Portuguese-adapted lines \citep[Tucano3, S5-Nano, GAIA, AMALIA and lumi;][]{correa2026tucano3,maritaca2026s5nano,camilo2025gaia,simplicio2026amalia,ceia2026lumi}. The API models come from OpenAI \citep{openai2026gpt6,openai2026gpt54nano}, DeepSeek \citep{deepseek2026v41flash}, Z.ai \citep{zai2026glm53} and Mistral \citep{mistral2026small4}.

\paragraph{The benchmark resolves the whole capability range.} Scores run from 0\% to 99.2\%. A paired bootstrap over tasks separates 293 of the 325 model pairs (90\%) at the nominal 95\% level, without multiplicity control, and chaining adjacent models that it does not separate yields six tiers; even among the five models above 94\%, half of the pairs are separable. Every task is solved by at least 5 and at most 19 of the 26 models, and each is solved more often by stronger models (median correlation between solving a task and accuracy on the other tasks $r=0.82$, minimum 0.53), so no task is dead weight.

\paragraph{Scaling is clean, and size is not everything.} Accuracy rises monotonically with size in every family with at least three sizes and with generation at fixed size (Qwen3-4B 33.6\%, Qwen3.5-4B 78.3\%). An open-weight 27B model ties the best API model. At 4B parameters, however, scores span 0\% to 78.3\%. Most Portuguese-adapted models in our pool score far below the best multilingual model of their size: language adaptation alone does not produce agentic competence, which a pt-BR agent benchmark makes visible.

\begin{figure*}[t]
\centering
\includegraphics[width=\textwidth]{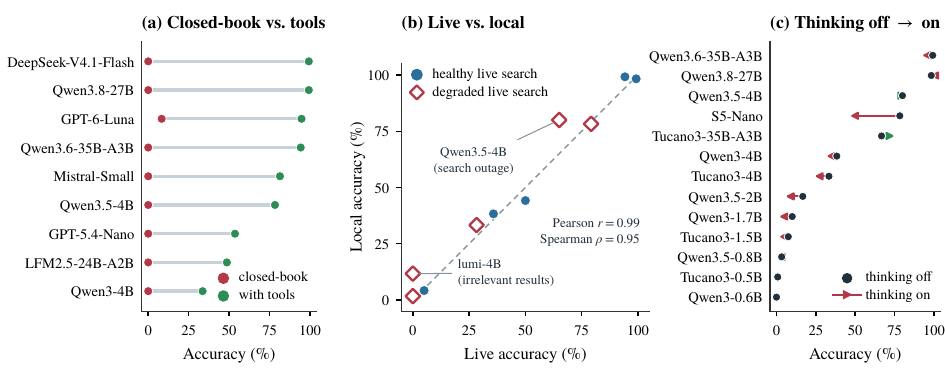}
\caption{Three highlight results. (a)~Accuracy without and with retrieval tools (closed-book: final task file for DeepSeek-V4.1-Flash and GPT-6-Luna, first round otherwise). (b)~Accuracy in the live and local environments for ten models; diamonds mark live runs whose web search was degraded. (c)~Accuracy with reasoning off (dot) and on (arrowhead) for thirteen model pairs.}
\label{fig:highlights}
\end{figure*}

\paragraph{Composition separates the tiers.} Top models keep at least 90\% on the expression families D--F, whereas mid-tier models collapse on them (S5-Nano: 90\% on single-value tasks, 44\% on expressions; LFM2.5-24B-A2B: 61\% and 23\%). Combining evidence across hops is the skill that distinguishes models once single retrievals are mastered.

\paragraph{Capability and reliability differ.} For API models, aggregate accuracy moves by at most 4.2\pp between attempts, yet GPT-5.4-Nano solves 86.7\% of tasks at least once and only 22.5\% every time. The gap between pass@3 and pass\textsuperscript{$\wedge$}3 is a measure of reliability that a single run cannot give.

\paragraph{Trajectories repeat.} For ten open-weight models, the three attempts at a task issued identical sequences of tool calls and received identical observations on 85\% to 100\% of tasks (120/120 for Qwen3.8-27B and Qwen3.5-4B). The snapshot guarantees only that the same call returns the same response; that whole trajectories of up to twenty steps also repeat is an observation about these models under their serving defaults. Where attempts differ, as for the API models, the tool responses are still fixed, so the variation comes from generation.

\subsection{Closed-Book: What Models Remember}
\label{sec:closedbook}

We ran models with the retrieval tools removed, leaving only the Python sandbox, in two rounds; planning was disabled in both. The first round ran thirteen models on an earlier revision of the task file, which shares 93 of its 120 tasks with the final one (1,560 attempts). Pooled accuracy is 2.7\% (42/1,560; 95\% interval 2.0--3.6); the best model, GPT-6.1-Sol, reaches 13.3\%, and eight models solve nothing. We then replaced 27 tasks, and the second round ran the final file on five models of three families, including every model that had scored more than once (600 attempts): GPT-6.1-Sol solves 10.8\%, GPT-6-Luna 8.3\%, DeepSeek-V4-Pro 5.8\%, and DeepSeek-V4.1-Flash and Mistral-Medium nothing. Their pooled accuracy is 5.0\% (30/600; 3.5--7.0), against 6.8\% for the same five models in the first round, and 82\% of the final tasks resist all five. The nine models with runs in both settings score 33.6\% to 99.2\% with tools (Figure~\ref{fig:highlights}a).

\paragraph{Recall is unstable, and replacing tasks did not remove it.} On the 93 shared tasks the five models have 41 successes in the first round and 24 in the second, and only 17 model--task pairs succeed in both: a single closed-book run under-counts what a model can recall. The 27 new tasks are no more resistant than the shared ones (6 of 135 attempts correct, against 24 of 465).

\paragraph{Where the leaks are.} In both rounds the correct answers come from the single-value families (37 of 42, then 28 of 30), whose hinge is one census figure behind an identification step. Expressions are almost untouched (5 of 507 attempts, then 2 of 195) and no model solved a GDP task (0/156, then 0/60). Frontier models hold a \emph{fuzzy} copy of the statistics: in the first round, their median relative error on single-value tasks is 3.4\% and 58\% of their answers are within 5\% of the truth, but only 11\% are exact. Exact-match grading on integers is what keeps these tasks hard, and what a tolerant judge would give away. The strongest closed-book models belong to families used in our construction-time probes (GPT-6, DeepSeek-V4; \citealp{deepseek2026v4}) and still solve 5.8--10.8\% of the final tasks, which confirms that a few probe attempts under-report leakage.

\paragraph{Do successful runs use the evidence?} Provenance records the designed route, and the gap above shows that tools raise accuracy; neither proves that a correct run relied on what it retrieved. In the traces of 16 models, all but one of 3,651 successful attempts call a retrieval tool, and in 94\% of the 3,473 checkable ones the gold value, or every recorded operand, is printed in a tool observation before the answer (1 of 28 for closed-book successes). A remembered hop combined with a retrieved one is not excluded (Appendix~\ref{app:closedbook}).

\paragraph{Coping with missing evidence.} Without tools, the GPT-6 and DeepSeek models answer from memory, GPT-6.1-Terra abstains on 86\% of tasks, and the remaining models call retrieval tools that do not exist (86--100\% of attempts), sometimes try to reach the network, and then fabricate values (Appendix~\ref{app:closedbook}; Ethics Statement).

\subsection{Live vs.\ Local: Whose Failure Is It?}
\label{sec:livelocal}

We ran ten models once in each environment with identical settings (1,200 paired attempts; Figure~\ref{fig:highlights}b).

\paragraph{Local scores track live scores.} Model accuracies in the two environments correlate at Pearson $r=0.99$ (Spearman $\rho=0.95$) and all four tiers keep their members. Pooled accuracy is 45.7\% live and 48.9\% local, a gap of 3.2\pp ($p=0.006$) that comes from degraded live runs: on the five runs with healthy live search pooled accuracy is the same (56.8\%), although 96 of the 600 task outcomes differ, 48 in each direction, which is less than two runs of the same model could differ by chance (Appendix~\ref{app:livelocal}). Agreement at this level does not make the environments equivalent task by task.

\paragraph{The live web failed half the time.} Web search was degraded in five of the ten live runs, in three ways: transport timeouts (1,097 in total), empty result lists (1,015) and lists of irrelevant pages. The outage that hit Qwen3.5-4B accounts for its whole 15.0\pp deficit: on the 53 attempts with working search the environments agree within three tasks, and on the 67 without it the live run loses 15 more tasks and hits the step limit three times as often. S5-Nano went through the same outage almost unharmed by falling back to the Wikipedia and IBGE tools, so the damage of an outage depends on the model, which rules out a uniform correction.

\paragraph{A silent failure.} During one live run the search engine answered every query with well-formed lists of unrelated pages (94\% of 940 judged result lists, against 0\% locally). Transport-level health counters barely register this. The model repeated its queries until the step limit and scored 0/120. In the local environment it scores 11.7\%, the only significant change after correction (Holm $p=0.001$). Without the local run, its live score would read as total model failure.

\paragraph{Model-side failures reproduce.} Across the ten models, the step-limit rate, the code-error rate and the repeated-action rate correlate at $r\geq 0.97$ between environments. Two models at the floor fail identically in both. The local mode thus works in both directions: it clears the model in one case and the environment in the other.

\paragraph{What the closed world costs.} The snapshot can lack a shortcut that the open web offers: one task is solved live by three models from a search snippet that names the answer, and one model loses eight ranking tasks locally because it searches instead of querying the structured tool. Local mode thus rewards using authoritative tools slightly more than the live web does (Appendix~\ref{app:livelocal}).

\subsection{Does Reasoning Help the Agent?}
\label{sec:thinking}

We ran thirteen model pairs with reasoning off and on: nine hybrid models that toggle it, and four Tucano3 sizes whose instruct and reasoning variants are separate checkpoints (Figure~\ref{fig:highlights}c). The pooled statistics use only the hybrid models, where the checkpoint does not change.

Under our code-action format, enabling reasoning lowered end-to-end accuracy. Pooled over the hybrid models, accuracy falls from 47.1\% to 39.8\% ($-7.3$\pp; 127 tasks lost, 48 gained; $p<10^{-8}$), and eleven of thirteen pairs lose or tie; only S5-Nano changes significantly on its own ($-31.7$\pp). The loss is associated with the action interface: between 0\% and 95\% of steps with reasoning on end without an executable action, against at most 2\% with it off for all but the two smallest models. Either the reasoning exhausts the per-step token budget, or it closes and the model writes its action without opening the code block. Accuracy loss tracks this rate, and the three models that keep it at 0--2\% are the three that do not lose accuracy. On the 597 tasks where the reasoning attempt had no broken step, the two modes solve almost the same number (348 and 338; $p=0.35$); this comparison is descriptive, since reasoning itself decides which attempts enter the subset. We therefore read the result as a finding about reasoning-enabled generation under a code-action interface with fixed per-step budgets, not about reasoning as such (Appendix~\ref{app:thinking}).

\section{Discussion and Conclusion}
\label{sec:discussion}

\paragraph{What the four criteria buy.} Each criterion removed a specific confound from our own results. Without the closed-book runs, we would not know that frontier models sit within 5\% of many answers, nor that exact matching is what protects those tasks. Without a validated deterministic grader, a 99\% score and an 11\% closed-book score would both carry an unknown judge error. Without the snapshot, one model's 15-point deficit and another's 0\% would have been reported as model properties. Without deterministic tool responses, the reasoning study could not attribute lost steps to the action format and not to the environment.

\paragraph{Lessons for benchmark builders.} Three findings generalize beyond our tasks. (i)~Closed-book resistance cannot be designed; it can only be measured, repeatedly, on several model families and with several attempts: replacing 27 tasks did not lower it, and fewer than half of one run's successes recurred in the next. (ii)~Live search fails silently and unevenly, so a live leaderboard partly ranks the days on which models were run. (iii)~Human verification of data says nothing about the grader; the two must be validated separately, and a restricted answer space is a cheap way to make the grader verifiable.

\section*{Limitations}
\label{sec:limitations}

\paragraph{Saturation at the frontier.} Five models exceed 94\% and two reach 99.2\%. Like other recent benchmarks \citep{chang2025globalpiqa,white2025livebench,chollet2025arcagi2}, the current version no longer separates the strongest systems, although it still resolves the rest of the range and exposes failure modes at every level. The expression families show how difficulty can be raised, but we have not yet built and validated a harder set. At its current form, \evidencequest aims to be a measurement that developers of small and open models can trust and reproduce, and a template whose difficulty can be raised by weaving more hops and operands.

\paragraph{Numeric answers only.} All 120 answers are integers or floats, a choice that follows from where our grader is most reliable. The benchmark therefore does not cover tasks whose natural answer is an entity, a list or free text, and the grader's textual types are validated only on synthetic cases.

\paragraph{Narrow sources, one language, small size.} Evidence comes from four source families dominated by Brazilian municipal statistics, the tasks are in pt-BR, and there are 120 of them, which gives wide confidence intervals for single runs (about $\pm 9$ points at 50\%). Results may not transfer to other domains, languages or interaction modes such as GUI browsing.

\paragraph{Residual leakage and filtering bias.} Closed-book accuracy on the final task file is 5.0\% for five frontier models and reaches 10.8\% for one; it will grow with future models, and a single run under-counts it. The final round covers three model families and, like the first, disables planning together with the tools, so the contrast with the tool runs changes two factors. Tasks were filtered with probes on specific model families, which makes the benchmark harder for those families than for unrelated ones. More broadly, writing tasks over public, archival facts that no model can answer from memory remains an open problem: short of asking open research questions, resistance can be monitored but not guaranteed. A correct answer also does not prove that every hop was retrieved; our trace check covers only values printed in observations.

\paragraph{A closed world.} The local environment has no pages beyond its snapshot, which is seeded with the gold sources and selected confounders and may make discovery easier than the open web; it never returns an empty result list and does not reproduce transient failures. It slightly favors agents that use the structured tools. It also fixes the evidence at one date, whereas agencies revise some series; gold answers must be re-verified before each release.

\paragraph{Protocol.} One agent scaffold, one prompt and a 20-step limit were used throughout, so the results describe numeric public-data tasks under one code-acting scaffold and not pt-BR web-agent capability in general. Repeated attempts were run only to measure the effect of sampling (temperature and top-$p$) under each backend's defaults; for most open-weight models the three attempts coincide, so they say nothing about variance under other decoding settings. Per-step token budgets differed between models with different context windows. The reasoning study covers small and mid-sized open models and may not hold for frontier reasoning models that have tunable reasoning budgets (e.g., \tool{low}, \tool{m}, \tool{max}, etc.). The first grader audit covered submitted answers of open-weight models on an earlier task revision; the second covers the final pipeline, API models and attempts without a submitted answer, but has only 60 samples.

\section*{Ethics Statement}
\label{sec:ethics}

\paragraph{Data and licenses.} All tasks are built from public sources: official statistics (open public data), Wikipedia (CC BY-SA 4.0), and Crossref and arXiv metadata (CC0). Tasks that mention people refer to public figures and to facts stated in their encyclopedia entries. The snapshot redistributes third-party web pages as captured, with their URLs, solely to make evaluation reproducible; these pages remain under their owners' terms, and we provide a takedown procedure. Tasks and code are released under Apache~2.0.

\paragraph{Human review.} The grader audit followed a written protocol (Appendix~\ref{app:grader}). The two independent reviewers were invited contributors, and the adjudicator was the first author.

\paragraph{Agent behavior.} In the closed-book setting, several models attempted to leave the Python sandbox when retrieval tools were unavailable. No attempt obtained network access. One model found that format-string attribute traversal reaches interpreter internals in the sandbox we used; we report this so that others who run untrusted model-written code apply additional isolation, and we recommend running the harness inside a container without network access in local mode. The same runs show models presenting fabricated figures as answers, a risk for any deployment in which retrieval can fail silently.

\paragraph{Broader impact.} A benchmark that runs offline, on free tools and without a paid judge lowers the cost of participating in agent evaluation, which matters for groups working on smaller models and on languages other than English. A frozen snapshot can also leak into training data; it is released under pinned revisions, so that results can be tied to a version and contamination can be dated. Public release also allows search-time contamination, in which a live agent retrieves the benchmark itself \citep{han2025stc}; the local mode is immune to it. For each versioned release we plan to re-verify the gold answers against their sources, repeat the grader audit on fresh outputs and repeat the closed-book runs on current models.

\section*{Acknowledgments}
\redact{

Polyglot is a project funded by:

\begin{itemize}
  \item The German Federal Ministry of Education and Research (BMBF) and the Ministry of Culture and Science of the State of North Rhine-Westphalia (MWK) as part of TRA Sustainable Futures (University of Bonn) and the Excellence Strategy of the federal and state governments.
  \item The German Federal Ministry of Research, Technology and Space (BMFTR) through the AI Methods Verbundprojekt SciLiTERA.
  \item The State of North Rhine-Westphalia as part of the Lamarr Institute for Machine Learning and Artificial Intelligence.
\end{itemize}

We also gratefully acknowledge access to the Marvin and Bender clusters, hosted by the University of Bonn, and maintained by the university's High Performance Computing Team. We also appreciate the support team that maintains the Bonn Analysis Facility (BAF) for its constant support and maintenance of the infrastructure we all share.

In addition to these local computing resources, we gratefully acknowledge the Gauss Centre for Supercomputing e.V. (www.gauss-centre.eu) for funding this project by providing computing time on the GCS Supercomputer JUPITER Booster at the Jülich Supercomputing Centre.

Aniket Sen also acknowledges DFG funding under CRC 1639 NuMeriQS (Project No.\ 511713970).
}

\bibliographystyle{acl_natbib}
\bibliography{custom}

\appendix

\section{Benchmarks Against the Four Criteria}
\label{app:related}

This appendix justifies the entries of Table~\ref{tab:criteria}. The assessments reflect our reading of the cited versions of each paper. A mark of ``not addressed'' is not a judgment on the quality of a benchmark; several of these works pursue goals (open-ended reports, freshness, multilinguality) for which a live environment or a model-based judge is a deliberate choice.

\subsection{Four Representative Benchmarks}

\paragraph{GAIA \citep{mialon2024gaia}.} \emph{Capability isolation:} the authors explain that a task may be solved through different combinations of capabilities and state that they do not benchmark tool usage at a fine grain. In their experiments, models without tools sometimes answer questions categorized as requiring web browsing, which they attribute mainly to memorization of intermediate facts. GAIA evaluates whether a system produces the correct answer, not whether it shows the intended agentic behavior, yet it is widely used to assess assistants with tools. \emph{Evaluation verifiability and grader reliability:} GAIA acknowledges that model-based evaluation can inherit biases and relies on answer matching, favoring tasks with short factual answers. The paper does not validate the matcher empirically; string matching can fail on answers that are correct but phrased differently. \emph{Environmental reproducibility:} the authors discuss websites that change or disappear, describe their GPT-4-with-plugins results as an oracle estimate obtained with manually selected and unstable plugins, and acknowledge that results are not easily reproducible.

\paragraph{MARCA \citep{almeida2026marca}.} \emph{Capability isolation:} questions require gathering information about several entities across pages, which suits web interaction, but the benchmark does not establish that they cannot be answered from parametric knowledge (its example about a past awards ceremony may be known to a model), and no closed-book ablation is presented. \emph{Evaluation verifiability:} a pinned GPT-4.1 judge receives the question, the answer and a manually written checklist and makes one binary decision per item. The checklist makes the judgment more interpretable than a holistic score, but the score remains a model output, and the pinned version has a scheduled shutdown date, after which results cannot be reproduced. \emph{Grader reliability:} three runs per question measure variation in agent performance, not the correctness of the judge. A validation would compare judge decisions with independent human labels per checklist item, include fluent but wrong answers, and report false-positive and false-negative rates. \emph{Environmental reproducibility:} search and scraping go through a paid API, and some checklists are computed at evaluation time from live pages, so scores vary with API availability, ranking, site changes and access restrictions.

\paragraph{GAIA-v2-LILT \citep{kim2026gaia}.} \emph{Capability isolation:} the limitations section acknowledges that the review process includes no baseline agent testing, which would detect both search failures and models bypassing tools through memorized data. \emph{Evaluation verifiability:} agents are scored by exact match as in GAIA; LLM judges are used in the construction and auditing workflow (fluency, adequacy, query--answer compatibility, cultural appropriateness), together with deterministic filters. \emph{Grader reliability:} the paper is a good example of layered quality control for benchmark \emph{data} (deterministic checks, separate judges, bilingual linguists and an independent meta-review), which we follow in spirit. It does not quantify the error rates of the mechanism that scores agents. \emph{Environmental reproducibility:} agents use a commercial search API among other tools, and the authors note that they did not test whether it retrieves the required evidence. The paper also shows that benchmark quality itself moves the scores, which supports our premise that measured performance is a property of the benchmark and its environment as well as of the model.

\paragraph{LiveNewsBench \citep{zhang2026livenewsbench}.} \emph{Capability isolation:} this is the reviewed benchmark that comes closest to separating retrieval from recall empirically. Questions derive from news that postdates training cutoffs, splits are refreshed quarterly, and the closed-book condition is run: without search, accuracy falls by 17 to 74.5 points and stays between 3.5\% and 21.5\%. Two caveats remain. The set is not adversarially filtered, and the authors show that models can reach answers offline through world knowledge and reasoning, so the claim is statistical and not per item. Freshness is enforced by release date, so closed-book rates must be re-measured for each new model. The reported score also depends on the search budget (gains of 4 to 64.5 points from one to seven searches) and on tool-format compliance. \emph{Evaluation verifiability:} answers are graded by GPT-4.1 with the SimpleQA prompt. LLMs are also embedded in construction, where the same model family writes queries, filters articles, creates question--answer pairs and re-derives the answers for self-consistency; a systematic preference of these models can propagate into the retained set. \emph{Grader reliability:} the paper reports a human-verified set of 200 samples and an independent re-verification of 100 annotations (19\% rejected, 92\% agreement with the original annotator). These figures validate the data and the guidelines. No false-positive or false-negative rate is reported for the judge, and there is no test on paraphrases or plausible wrong answers. \emph{Environmental reproducibility:} every rollout passes through a third-party search API and fetches full pages; the authors state that results through official search APIs are ``not a fair, controlled comparison.'' Articles are archived at authoring time, which stabilizes construction but not evaluation, and each release has a recurring cost, so an unrefreshed release drifts toward the memorization regime that the design avoids.

\subsection{Twelve Further Benchmarks}

\begin{description}[leftmargin=1em,itemsep=2pt,topsep=3pt,font=\normalfont\bfseries]
\item[BrowseComp \citep{wei2025browsecomp}.] Every rollout depends on the live web, and short answers are judged by an LLM grader that is not validated as a matcher. Capability isolation is addressed: the paper includes closed-book comparisons with models that have no browsing.
\item[BrowseComp-ZH \citep{zhou2025browsecompzh}.] A Chinese counterpart of BrowseComp, evaluated on the live web with LLM grading of short answers. Like BrowseComp, it includes closed-book comparisons with models without search, so capability isolation is addressed.
\item[K-BrowseComp \citep{lee2026kbrowsecomp}.] A Korean browser benchmark derived from BrowseComp and run on the live web with LLM grading; human verification covers the data and not the grader, and no closed-book ablation against Korean parametric knowledge is reported.
\item[HyperBrowseComp \citep{aji2026hyperbrowsecomp}.] Evaluated through provider-native search and a shared external retrieval harness, so results reflect search infrastructure; short answers are accepted by a model-based grader. Capability isolation is addressed partially, through a heuristic pass with a model without internet access.
\item[EvoBrowseComp \citep{wang2026evobrowsecomp}.] Questions are synthesized by traversing the live web and the benchmark is designed to be regenerated, so the data is never frozen; LLM agents generate and filter the items, and final answers are LLM-graded.
\item[SealQA \citep{pham2026sealqa}.] Search-augmented evaluation over the live web with a SimpleQA-style LLM grader; the paper concedes that some questions are answerable from world knowledge and reasoning without retrieval.
\item[InfoDeepSeek \citep{xi2025infodeepseek}.] Deliberately evaluates in real-world, dynamic web environments with no frozen corpus, so scores depend on the state of the search engine at run time; accuracy, utility and compactness are computed with model-based metrics.
\item[WideSearch \citep{wong2026widesearch}.] 200 broad information-seeking tasks answered on the live web. Success is decided by a row-matching pipeline that mixes automated checks with model and human cross-validation; no false-positive or false-negative rates are reported, and there is no closed-book ablation.
\item[Mind2Web~2 \citep{gou2025mind2web2}.] Task-specific judge agents score correctness and source attribution, so the score rests on a model-based evaluator; tasks require real-time browsing and their answers vary over time.
\item[DeepResearch Bench \citep{du2026deepresearchbench}.] The reference-based report score is produced by an LLM judge and validated only through aggregate alignment with human judgment; agents search the live web, and no closed-book ablation is reported.
\item[DeepResearch Bench~II \citep{li2026deepresearchbench2}.] 9,430 binary rubrics derived from expert reports are scored by an LLM; the human effort validates the rubrics and not the error rates of the grader. Agents search the live web.
\item[CompareDR \citep{wu2026comparedr}.] A hybrid LLM evaluator performs pointwise audits and pairwise comparisons and is validated against 80 blinded human preferences (86.25\% agreement), without false-positive or false-negative rates; the graded reports come from systems that answer open-web queries.
\end{description}

\subsection{Two Frozen-Environment Benchmarks}

Two benchmarks already freeze their environment, and we list them in Table~\ref{tab:criteria} because they are the closest precedents for our fourth criterion.

\begin{description}[leftmargin=1em,itemsep=2pt,topsep=3pt,font=\normalfont\bfseries]
\item[WebArena \citep{zhou2024webarena}.] Agents act on self-hosted, containerized copies of four websites, so the environment is reproducible. Success is decided by programmatic checks of the returned answer and of the resulting site state; these are deterministic except for a fuzzy answer match that calls a language model, hence the partial mark. The paper reports no error rates for these validators. Capability isolation is not assessed: the tasks act on site-specific state, and recall of public facts is not the concern there.
\item[BrowseComp-Plus \citep{chen2026browsecompplus}.] Pairs the BrowseComp questions with a fixed, human-verified corpus of about 100,000 documents, which makes retrieval reproducible and lets retriever and agent be studied separately. Final answers are graded by an LLM judge whose error rates are not reported, and the paper adds an oracle condition with the supporting documents in context, but no condition without retrieval.
\end{description}

\evidencequest does not introduce frozen retrieval. What it adds to these two is a heterogeneous tool chain (web search, page fetching and four structured APIs) served offline in the formats of the live tools, a paired live counterpart that measures what freezing changes, and scoring without a model.

\section{Task Weaving in Detail}
\label{app:weaving}

\subsection{Task Format and Sources}

A task is one JSON object with an identifier (the MD5 hash of the prompt), the prompt in pt-BR, the gold answer, the answer specification read by the grader (\tool{answer\_type} and, optionally, aliases, units, tolerances and list ordering), and a \tool{sources} list. Each source is a URL and a one-line note that states the fact the URL proves, written as the tools display it (e.g., ``7851 habitantes''). The harness reads only the prompt, the gold answer and the answer specification; the sources can never affect a score. They serve reviewers, who can verify an answer without redoing the research, and the snapshot builder, which derives from them what the offline environment must contain (Appendix~\ref{app:environment}).

The 120 tasks carry 414 source entries (2--8 per task). Table~\ref{tab:sources} shows their distribution.
\begin{table}[h]
\centering
\footnotesize
\setlength{\tabcolsep}{3pt}
\begin{tabular}{@{}p{1.6cm}rrp{3.65cm}@{}}
\toprule
\textbf{Source family} & \textbf{Entries} & \textbf{Share} & \textbf{What tasks take from it} \\
\midrule
IBGE (two public APIs) & 255 & 62\% & municipal population, area, density, GDP value added, cattle herds \\
Portuguese Wikipedia & 125 & 30\% & identifying people, works and places from described attributes \\
Crossref & 32 & 8\% & author counts, page ranges and years of mid-tail articles \\
arXiv & 2 & $<$1\% & submission dates \\
\bottomrule
\end{tabular}
\caption{Evidence sources of the 120 tasks.}
\label{tab:sources}
\end{table}

\subsection{Weaving Techniques}

Table~\ref{tab:techniques} lists the five techniques. Most tasks combine two or three of them.

\begin{table}[h]
\centering
\footnotesize
\setlength{\tabcolsep}{3pt}
\begin{tabular}{@{}p{3.15cm}p{4.2cm}@{}}
\toprule
\textbf{Technique} & \textbf{What it forces the agent to do} \\
\midrule
\textsc{filter-and-intersect} & Find \emph{which} entity satisfies several constraints, e.g.\ by ranking a whole table. \\
\textsc{extract-obscure-fact} & Retrieve a precise, low-salience public fact buried in a table or record. \\
\textsc{temporal-snapshot} & Recover a value as it was at a specific date or census, not its current state. \\
\textsc{retrieve-calculate} & Retrieve exact values and compute over them; computation is never requested on its own. \\
\textsc{multi-hop-retrieval} & Chain dependent lookups in which each answer seeds the next query. \\
\bottomrule
\end{tabular}
\caption{The five weaving techniques.}
\label{tab:techniques}
\end{table}

\subsection{Task Families and Examples}

For analysis we group the tasks into six families by weaving pattern (Table~\ref{tab:families}). The examples below are English glosses of the original pt-BR prompts.

\begin{table}[h]
\centering
\footnotesize
\begin{tabular}{@{}clr@{}}
\toprule
 & \textbf{Pattern} & \textbf{Tasks} \\
\midrule
A & person $\rightarrow$ birthplace $\rightarrow$ population & 27 \\
B & landmark $\rightarrow$ municipality $\rightarrow$ population & 28 \\
C & ranking over a table $\rightarrow$ population & 26 \\
D & expression: population and area & 12 \\
E & expression: bibliographic operands & 15 \\
F & expression: municipal GDP components & 12 \\
\bottomrule
\end{tabular}
\caption{Task families in the released task file. Populations, areas and GDP components come from IBGE; bibliographic operands come from Crossref, alone or mixed with IBGE values. The first closed-book round (Appendix~\ref{app:closedbook}) used the preceding revision, in which the same classifier assigned 22 tasks to B and 32 to C; 27 tasks were replaced afterward.}
\label{tab:families}
\end{table}

\begin{tcolorbox}[colback=seagreen!4,colframe=seagreen!60,boxrule=0.4pt,left=3pt,right=3pt,top=2pt,bottom=2pt,fontupper=\footnotesize,breakable]
\textbf{A.} ``The Brazilian mathematician born on 7 April 1949, known for discovering the minimal surface that bears his surname, was born in a municipality in the interior of Paran\'a. What was the resident population of that municipality in the 2000 Demographic Census, according to IBGE? Answer only with the integer number of inhabitants, without a thousands separator and without other words.'' \hfill Gold: 7851

\smallskip
\textbf{B.} ``The state park in Minas Gerais created in 1973, famous for its caves and for the \emph{Janela do C\'eu}, lies in the Ibitipoca range. What was the resident population in the 1991 Demographic Census of the municipality where the park is located, according to IBGE? [format instruction]'' \hfill Gold: 14641

\smallskip
\textbf{C.} ``According to IBGE's 2022 Demographic Census, the municipality with the third-highest population density in Piau\'i had what resident population in the 1991 Demographic Census? [format instruction]'' \hfill Gold: 16191

\smallskip
\textbf{D.} ``Compute $((59 + y) \times (x + 39))$. Let $x$ be the territorial area (km\textsuperscript{2}) of the municipality where the essayist, poet and novelist from Minas Gerais born on 29 September 1936 was born, and $y$ the territorial area (km\textsuperscript{2}) of the municipality with the second-largest resident population of Par\'a in the 1991 Census, both according to the 2022 Census. Answer only with the number, with two decimal places separated by a point.'' \hfill Gold: 27670810.07

\smallskip
\textbf{E.} ``Compute $((y \times (z + 58)) / (x / y))$. Let $x$ be the number of authors of the article [title] published in 2013 in \emph{Hoehnea}; $y$ the number of pages of the article [title] published in 2012 in \emph{Semina: Ci\^encias Agr\'arias}; and $z$ the sum of the 2013 GDP at current prices (thousand reais) of the two municipalities with the highest population densities of Para\'iba according to the 2022 Census. [format instruction]'' \hfill Gold: 340024256

\smallskip
\textbf{F.} ``Compute $(((x - z) - (z + y)) - 84)$. Let $x$ be the 2019 gross value added of industry (thousand reais) of the municipality with the third-largest area of Rond\^onia; $y$ the population estimated by IBGE on 1 July 2008 for that municipality; and $z$ the population estimated on 1 July 2008 for the municipality where the Luso-Brazilian baroque priest and moralist writer born in 1652 was born. [format instruction]'' \hfill Gold: 219997
\end{tcolorbox}

The source list of task A has two entries: the Wikipedia article that gives the birthplace (Congonhinhas, PR), and the IBGE API call that returns its population in 2000. Task F has five: the biography, two population estimates, the state ranking by area, and the GDP table.

\subsection{Why Closed-Book Resistance Cannot Be Predicted}

Our working assumption is that the whole public internet is potentially known to the model. The sources we use are public, long-lived and heavily mirrored, which is what makes them good evidence and also what places them in training data. Six observations from our probing rounds explain why authoring-time intuition fails. (i)~Fame is a weak proxy: models reproduced census populations of small municipalities. (ii)~Recall is stochastic: several tasks were solved in one of five attempts, so a single probe under-reports leakage. (iii)~Derived values are free once the operands are recalled, since arithmetic is deterministic. (iv)~Small value spaces (an author count, a one-digit page count) can be hit by chance. (v)~The target moves with every model generation, and different models know different things. (vi)~Identification does not help if the entity is known: ``where was X born?'' followed by a lookup is two recalls for a model that knows both.

The construction-time probes used models from three families (GPT-6, GLM-5.3 and DeepSeek-V4). Under the rules below, 87\% of candidate tasks resisted these probes on average; the remainder were moved to a rejected set and rebuilt.

\subsection{The Twelve Hardness Rules}

\begin{enumerate}[leftmargin=*,itemsep=1pt,topsep=3pt]
\item \textbf{Assume the headline fact is in the weights.} The hinge of a task must live in a table, a footnote, an annex or an administrative record.
\item \textbf{Never state a value the answer depends on.} Identifiers count as values: an arXiv identifier encodes a date, a DOI a registrant and year.
\item \textbf{Never name the entity the model has to identify.} Describe it by attributes, so that the first hop is a lookup and not a name match.
\item \textbf{Prefer entity identification over value lookup.} Filtering and intersecting forces enumeration; a lookup on a named entity degenerates into recall.
\item \textbf{Treat census tables as famous, area included.} Headline census totals are memorized even for mid-sized cities, and area is repeated in every infobox. Area is better used as an identifier (``the largest municipality of the state'') than as an operand.
\item \textbf{Retire the ``year gap between two famous companies'' shape.} Founding years of well-known companies are free recall however the arithmetic is arranged.
\item \textbf{Retire famous-paper bibliometrics.} Use mid-tail works and fields that are not in the abstract.
\item \textbf{Ban textbook constants and world records as hinges.}
\item \textbf{Make every expression depend on at least two retrieved values.} Perturbing any operand must change the result; reject canceling sub-expressions and expressions dominated by a constant.
\item \textbf{Make every hop non-obvious and the chain non-memorable.} Join facts from different domains, so that the pair is not stored together.
\item \textbf{Reach for low-republication sources.} The fewer places a fact is repeated, the less likely it is in the weights.
\item \textbf{Probe before shipping, and never repeat a shape.} A task must fail without tools and succeed with them; expression skeletons are unique across the dataset.
\end{enumerate}

In the released set these rules translate into the following levers: more hops and sources per task; interdependent steps, in which the first lookup selects the entity of the next; non-headline variables such as municipal GDP and its sectoral components; hand-built expressions that are unique dataset-wide; cross-domain joins (a bibliographic record woven with a statistical value); aggregates over sets that need a whole table; people described by attributes and chosen from the mid-tail (8--22 Wikidata sitelinks); and large value spaces. Every operand was fetched live, re-derived in a second pass with the cache bypassed, and stored with its source note.

\subsection{Trade-offs}

Adversarial filtering makes the benchmark harder for the filtering models and their relatives than for unrelated models, which should be kept in mind when comparing them. More hops also make the tool-using setting costlier and add places where a prompt can become ambiguous (ties in a ranking, renamed municipalities, biographies that disagree across sources); rankings must have a margin to the next candidate, and person and place claims are checked against more than one source. Some series are revised by the agency after we record them, so notes carry retrieval dates and gold answers are re-verified before a release.

\section{The Grader and Its Validation}
\label{app:grader}

\subsection{Answer Types}

The grader implements seven answer types (Table~\ref{tab:answertypes}). A type is declared per task or inferred from the gold answer. Conventions follow pt-BR usage and are deliberately not language-neutral: for integers a dot is a thousands separator (\texttt{5.000} is 5000), whereas for floats a dot is the decimal mark; a decimal comma is always understood; tokens with a single separator and a three-digit tail (\texttt{84,795}) are ambiguous and match under either reading. An answer that carries more than one independent number is rejected, which is why prompts ask for the number alone. The released tasks declare no tolerance: an integer must match exactly, and a float must be given with the number of decimals that the prompt requests (for example, ``with two decimal places separated by a dot''). An answer of 4136.57453815261 to a task whose gold value is 4136.57 is therefore graded wrong. We consider this the intended behavior, since following the stated output format is part of the task; what the grader tolerates is representation (thousands grouping, decimal comma, surrounding unit text), not precision.

\begin{table}[h]
\centering
\footnotesize
\begin{tabular}{@{}lp{5.7cm}@{}}
\toprule
\textbf{Type} & \textbf{What the grader accepts} \\
\midrule
\texttt{integer} & exact integer; thousands separators, Roman numerals and a single number inside unit text \\
\texttt{float} & numeric match under an explicit absolute or relative tolerance (exact if none); decimal comma, scientific notation, simple fractions \\
\texttt{quantity} & numeric match plus a listed unit; no unit conversion \\
\texttt{entity} & equality after folding case and accents, declared aliases, a trailing parenthetical \\
\texttt{date} & a calendar day in common numeric and long pt-BR formats \\
\texttt{list} & same items, ordered or unordered as declared \\
\texttt{exact} & whole string after normalization; never a substring \\
\bottomrule
\end{tabular}
\caption{Answer types implemented by the grader. The released tasks use only \texttt{integer} (116) and \texttt{float} (4).}
\label{tab:answertypes}
\end{table}

\subsection{First Human Audit}

\paragraph{Sampling.} The first audit was run during construction, on the task revision that preceded the final one. Ten open-weight models, served with vLLM with reasoning disabled and context trimming on, attempted each of the 120 tasks three times with at most 20 steps. From their recorded attempts we sampled 300 that ended with a final answer (attempts that hit the step limit or ended in an error were excluded): 150 graded \emph{success} and 150 graded \emph{fail}, spread as evenly as possible across models and preferring distinct tasks. Weak models contribute few successes.

\paragraph{Protocol.} For each sample a reviewer reads the prompt, the model's final answer, the gold answer, the grader's verdict, the answer specification and the sources with their notes, and opens the URLs. The reviewer checks two things: whether the sources support the gold answer, and whether the final answer is really equivalent to it (looking for formatting differences or a different valid reading of the question). The reviewer then records whether the verdict is correct (yes, no, or cannot verify) and, if not, a reason code: ground truth wrong, ambiguous question, equivalent answer rejected for format, wrong answer accepted, or other. Reviewers A and B annotate all samples independently. Reviewer C adjudicates the samples on which they disagree, blind to their labels; the final label is the majority.

\paragraph{Measures.} Grader agreement is the fraction of samples whose final label upholds the verdict, with a 95\% Wilson interval \citep{wilson1927interval}, reported separately for the two strata to give the false-accept and false-reject rates. For annotation reliability we report raw agreement $p_o$ and Gwet's AC1 \citep{gwet2008ac1}, $\text{AC1}=(p_o-p_e)/(1-p_e)$ with $p_e=2\pi(1-\pi)$ and $\pi$ the mean proportion of ``yes'' labels. We prefer AC1 to Cohen's $\kappa$ \citep{cohen1960kappa} because almost all labels are ``yes'', a setting in which $\kappa$ is misleadingly low \citep{feinstein1990paradox}.

\paragraph{Results.} Reviewers A and B gave the same label on 299 of 300 samples ($p_o=0.997$, AC1 $=0.997$). The single disagreement was a \emph{fail} sample of the national-park task discussed below: one reviewer agreed with the grader and the other flagged the ground truth; the adjudicator upheld the verdict because the model's answer was wrong under any reading of the sources. Table~\ref{tab:audit} gives the agreement per stratum.

\begin{table}[h]
\centering
\footnotesize
\setlength{\tabcolsep}{3pt}
\begin{tabular}{@{}lrrcc@{}}
\toprule
\textbf{Stratum} & $n$ & \textbf{Upheld} & \textbf{Agreement} & \textbf{95\% CI} \\
\midrule
Overall & 300 & 297 & 0.990 & 0.971--0.997 \\
Graded \emph{success} & 150 & 147 & 0.980 & 0.943--0.993 \\
Graded \emph{fail} & 150 & 150 & 1.000 & 0.975--1.000 \\
\bottomrule
\end{tabular}
\caption{First human audit of the grader's verdicts. Of the 150 accepted answers, 3 should have been rejected (0.020; 0.007--0.057); of the 150 rejected answers, none should have been accepted (0.000--0.025). The sample is balanced by verdict, so these rates are conditional on the grader's verdict; they are not error rates conditional on the human label, and the overall figure is not an estimate of agreement under the natural mix of outcomes.}
\label{tab:audit}
\end{table}

\paragraph{Fixes.} The three overturned verdicts were one harness bug: attempts in which the agent called \tool{final\_answer} with an empty value (a null final answer) were never graded and kept a \emph{success} status. These attempts did submit an answer, which is why they were in the sample although attempts that hit the step limit were not. All three came from one model and were flagged by both reviewers independently; the bug was corrected. The audit also exposed a task about a national park spanning ``four municipalities'' relied on a Wikipedia article whose list of municipalities differs between its Portuguese and English editions, neither of which supports the gold answer. The task was replaced by one built only from census tables, and all tasks were re-checked against this issue.

\subsection{Second Human Audit: the Final Pipeline}

The first audit leaves three gaps: it covers only open-weight models, only attempts that submitted an answer, and a pipeline that was changed afterward. Of its 300 answers, 158 belong to tasks that are still in the released file. We therefore audited the final pipeline again.

\paragraph{Sampling.} We drew 60 attempts from the runs behind Table~\ref{tab:leaderboard}: the five API models and eleven open-weight models (Qwen3 at three sizes, Qwen3.5-4B, Qwen3.6-35B-A3B, Qwen3.8-27B, LFM2.5-24B-A2B, S5-Nano, lumi-4B and both Tucano3-35B-A3B checkpoints). Attempts are stratified by how they ended and by the verdict (Table~\ref{tab:audit2}). When an attempt reaches the step limit, the harness asks the model once more for a final answer and grades it like any other; across the 9,360 attempts of the main study this happens 3,879 times and yields a correct answer 36 times, so these attempts form their own strata. Each stratum is split evenly between API and open-weight models, the picks rotate over the models, and a (model, task) pair appears at most once (50 distinct tasks). The protocol and the reviewers are those of the first audit.

\begin{table}[h]
\centering
\footnotesize
\setlength{\tabcolsep}{3pt}
\begin{tabular}{@{}lcrr@{}}
\toprule
\textbf{How the attempt ended} & \textbf{Verdict} & $n$ & \textbf{Upheld} \\
\midrule
Answer submitted & correct & 18 & 18 \\
Answer submitted & wrong & 18 & 18 \\
Step limit, answer elicited & correct & 8 & 8 \\
Step limit, answer elicited & wrong & 12 & 12 \\
Error, no answer & wrong & 4 & 4 \\
\midrule
All accepted answers & & 26 & 26 \\
All rejected answers & & 34 & 34 \\
\bottomrule
\end{tabular}
\caption{Second human audit, on the final pipeline (30 attempts from API models, 30 from open-weight models). Both reviewers upheld every verdict independently, so no adjudication was needed. With 26 and 34 samples, the 95\% upper bounds on the share of mistaken acceptances and rejections are 0.129 and 0.102.}
\label{tab:audit2}
\end{table}

\paragraph{Results.} Reviewers A and B agreed with the grader, and with each other, on all 60 samples. The sample is small and stratified, so it bounds the error rates only loosely (Table~\ref{tab:audit2}); its purpose is to check the cases that the first audit could not see.

\paragraph{Consistency of the recorded verdicts.} Three checks need no human judgment. (i)~Re-grading the 5,676 recorded answers of these sixteen runs with the released grader reproduces every stored verdict. (ii)~In all 26 runs of the main study, no attempt has a \emph{success} status without a matching answer; an empty submitted answer occurs three times and is recorded as a failure each time, so the bug found by the first audit does not recur. (iii)~Re-grading the 300 answers of the first audit with the released grader changes seven verdicts, all from accepted to rejected: the three empty answers, and four float answers with more decimals than the prompt requests (for example 13610.0893757503 for a gold value of 13610.09), which the pipeline accepted at the time and the strict precision rule above now rejects.

\subsection{Synthetic Stress Probe}

The audits measure the grader on answers that models produced, all of them numeric. To isolate the grader from models and tasks, and to cover the other types, we wrote 350 cases: for each of the seven types, 25 correct answers in a legitimate surface form (pt-BR thousands grouping, decimal commas, unit text, Roman numerals, long-form dates, declared aliases and units, values inside a declared tolerance) and 25 near misses (off-by-one values, wrong units, reordered lists, substring containment, spelled-out numbers, impossible dates, values just outside a tolerance). The cases run as a unit test through the same code path as evaluation. Table~\ref{tab:stress} reports sensitivity (accepted correct answers) and specificity (rejected wrong answers).

\begin{table}[h]
\centering
\footnotesize
\begin{tabular}{@{}lccc@{}}
\toprule
\textbf{Type} & \textbf{Sensitivity} & \textbf{Specificity} & \textbf{Acc.} \\
\midrule
\texttt{integer} & 24/25 & 24/25 & 0.96 \\
\texttt{float} & 23/25 & 25/25 & 0.96 \\
\texttt{quantity} & 22/25 & 25/25 & 0.94 \\
\texttt{entity} & 22/25 & 25/25 & 0.94 \\
\texttt{date} & 21/25 & 25/25 & 0.92 \\
\texttt{list} & 21/25 & 25/25 & 0.92 \\
\texttt{exact} & 19/25 & 25/25 & 0.88 \\
\midrule
All & 152/175 & 174/175 & 0.931 \\
Numeric (2 types) & 47/50 & 49/50 & 0.96 \\
Textual (5 types) & 105/125 & 125/125 & 0.92 \\
\bottomrule
\end{tabular}
\caption{Synthetic probe of the grader, 50 cases per answer type. Overall sensitivity is 0.869 (95\% CI 0.811--0.911) and specificity 0.994 (0.968--0.999).}
\label{tab:stress}
\end{table}

The grader is precise and not permissive. The single false accept is a word multiplier: ``500 mil'' (500 thousand) is graded as 500, because the parser reads the leading number and takes ``mil'' for unit text. Every other error is a correct answer that was refused, so accuracies measured with this grader are lower bounds. Table~\ref{tab:gradergaps} sorts the 24 errors into classes. No refused textual answer was semantically wrong; each was a correct answer in a format that the matcher does not fold.

\begin{table}[h]
\centering
\footnotesize
\begin{tabular}{@{}p{3.1cm}rp{3.4cm}@{}}
\toprule
\textbf{Failure mode} & \textbf{\#} & \textbf{Example (gold $\rightarrow$ answer)} \\
\midrule
Trailing or embedded qualifier & 7 & \emph{Rio de Janeiro} $\rightarrow$ \emph{Rio de Janeiro - RJ} \\
List formatting & 3 & \emph{A, B, C} $\rightarrow$ bulleted or numbered items \\
Word multipliers & 3 & 1200000 $\rightarrow$ \emph{1,2 milh\~ao} \\
Date representation & 3 & 28/08/1993 $\rightarrow$ 28/08/93 \\
Acronym punctuation & 2 & \emph{EUA} $\rightarrow$ \emph{E.U.A.} \\
Roman vs.\ Arabic numeral & 1 & \emph{S\'eculo XIX} $\rightarrow$ \emph{s\'eculo 19} \\
Range separator & 1 & \emph{1250 a 850 a.C.} $\rightarrow$ \emph{1250-850 a.C.} \\
Unicode minus & 1 & $-37$ with U+2212 \\
Unit case & 1 & \emph{12 cm\textsuperscript{2}} $\rightarrow$ \emph{12 CM2} \\
Trailing punctuation on a unit & 1 & \emph{1500 hab} $\rightarrow$ \emph{1500 hab.} \\
Digit-grouping ambiguity & 1 & 1000.0 $\rightarrow$ 1.000 \\
\bottomrule
\end{tabular}
\caption{The 24 grader errors on the synthetic probe. All are refusals of correct answers except one accepted word multiplier (``500 mil'' for 500).}
\label{tab:gradergaps}
\end{table}

\paragraph{Consequence for the release.} The two numeric types are those that the grader handles most faithfully (0.94 sensitivity and 0.98 specificity, against 0.84 and 1.00 for the textual types), because their accepted variation is representational and the parser models it explicitly. Textual answers vary in ways that require judgment: whether ``Rio de Janeiro - RJ'' is the same entity as ``Rio de Janeiro'' is a question that an LLM judge handles well and a parser does not. Since we prefer not to depend on a judge, the released tasks are numeric. Contributors who propose a non-numeric task are asked to test the grader on accepted phrasings and rejected near misses of that task and to report the checks.

\section{The Evaluation Environment}
\label{app:environment}

\subsection{The Search Backend as a Confounder}

Table~\ref{tab:ddg} compares two runs of the same model (Qwen3.6-35B-A3B), prompt and tool set on an earlier, 100-task version of the benchmark that drew mainly on Wikipedia. Only the provider behind \tool{web\_search} differs: DuckDuckGo, which is free, or Google through a paid API.

\begin{table}[h]
\centering
\footnotesize
\begin{tabular}{@{}lrr@{}}
\toprule
 & \textbf{DuckDuckGo} & \textbf{Google} \\
\midrule
Accuracy & 75\% & 90\% \\
Mean steps per task & 7 & 4 \\
Mean tokens per task & 10,122 & 6,290 \\
Mean time per task (s) & 42.4 & 27.0 \\
Web searches issued & 649 & 207 \\
\quad returning nothing & 186 (29\%) & 2 (1\%) \\
\quad clearly irrelevant & 117 (18\%) & 2 (1\%) \\
Accuracy, no search needed & 97.5\% & 95.5\% \\
Accuracy, search needed & 55.3\% & 85.1\% \\
Failures at the step limit & 27 of 44 & 1 of 17 \\
\bottomrule
\end{tabular}
\caption{One model, two search backends (earlier 100-task version of the benchmark).}
\label{tab:ddg}
\end{table}

The agent's reasoning is the same in both runs; it collapses only when it has to search. Failed tasks used 10.1 searches on average with DuckDuckGo (1.6 for solved ones), because the agent re-issues near-identical queries when it gets nothing useful. A dedicated Wikipedia tool cushioned the damage: it was called 2.3 times as often in the DuckDuckGo run, never returned an empty observation, and solved tasks after empty web searches.

\paragraph{Mitigations before the snapshot.} We responded in three stages. First, the empty-result message of the search tool was changed to point the agent to Wikipedia, and the Wikipedia tool, which matches article titles, was changed to return the closest titles when no exact match exists (previously 41\% of its calls missed). Second, each source family that the tasks cite was fronted by a structured tool (Table~\ref{tab:tools}), so that every task can be answered without \tool{web\_search}, which remains available as a general-purpose alternative. The design is deliberately redundant: a run should not collapse when the search backend misbehaves. Third, when live runs kept failing for reasons outside the agent (\S\ref{sec:livelocal}), we introduced the local mode.

\begin{table}[h]
\centering
\footnotesize
\setlength{\tabcolsep}{3pt}
\begin{tabular}{@{}p{2.95cm}p{4.4cm}@{}}
\toprule
\textbf{Tool} & \textbf{What the agent gets back} \\
\midrule
\tool{web\_search} & result list from Google (if an API key is set) or DuckDuckGo, biased to Brazil and Portuguese \\
\tool{visit\_webpage} & the page rendered as Markdown \\
\tool{wikipedia\_search} & a Portuguese Wikipedia article by title, or the closest titles \\
\tool{arxiv\_search} & title, authors, date, identifier, categories, abstract \\
\tool{crossref\_search} & title, author list with its count, year, venue, volume, page range with its length, DOI \\
\tool{ibge\_municipios} & a municipality's IBGE code, with state disambiguation \\
\tool{ibge\_dados} & population, estimates, area, density, GDP components, with unit, period and source URL; a state ranking if only the state is given \\
\bottomrule
\end{tabular}
\caption{Retrieval tools available to the agent. Three further tools (\tool{search\_artifact}, \tool{read\_artifact}, \tool{list\_artifacts}) read stored outputs.}
\label{tab:tools}
\end{table}

\subsection{The Local Snapshot}

In local mode a mock API server answers every network tool from a frozen snapshot. Each tool takes a base URL, so only the transport changes: tool names, arguments, output formats and error messages are the same, and tools that print provenance URLs print the live ones.

\paragraph{Contents.} Table~\ref{tab:snapshot} lists the 8,977 servable items of the snapshot used in this paper (built on 2026-11-06; 1.7\,GB). The builder derives its work list from the \tool{sources} of the tasks and adds 5--10 near-miss confounders per source, the pages harvested while searching for them, and the IBGE tables in full. A separate provenance file, never read by the server, records the role of each item (gold, confounder, harvested, bulk) and answer-leak flags for audits; a third file keeps raw live responses captured at build time, against which local answers are checked. A manifest stores the schema version, the snapshot date, the hash and row count of every file, and the library versions used to render pages. The raw responses downloaded by the builder are archived, so the snapshot can be rebuilt offline.

\begin{table}[h]
\centering
\footnotesize
\setlength{\tabcolsep}{4pt}
\begin{tabular}{@{}lrp{4.1cm}@{}}
\toprule
\textbf{Service} & \textbf{Items} & \textbf{Content} \\
\midrule
Web & 5,298 & raw HTML and the Markdown that \tool{visit\_webpage} returns \\
Wikipedia & 2,043 & pt and en articles: metadata, plain-text extracts, redirects \\
IBGE SIDRA & 555 & whole tables, one item per table, level, variable and period \\
IBGE agregados & 552 & the same tables in the second API's layout \\
Crossref & 500 & works \\
arXiv & 26 & Atom entries \\
IBGE localities & 3 & state and municipality lists \\
\midrule
Total & 8,977 & \\
\bottomrule
\end{tabular}
\caption{Contents of the local snapshot.}
\label{tab:snapshot}
\end{table}

\paragraph{Serving.} The server is task-agnostic: it receives no task identifier and never reads which documents are gold. Exact keys (URLs, DOIs, arXiv identifiers, Wikipedia titles) are canonicalised and looked up. IBGE queries are sliced from the stored tables into the response layout of the corresponding API. Free-text queries (web, Wikipedia search, arXiv, Crossref) are ranked with an in-house BM25 with a fixed tokenizer, accent folding and ties broken by document identifier. Anything outside the snapshot behaves as ``nothing found'' in the native format of the service: a 404 page, a missing article, an unknown DOI. Deterministic live failures are reproduced; for example, Wikipedia refuses the default client of \tool{visit\_webpage} with a 403 in both environments. A guard blocks non-loopback network access during local runs.

\paragraph{Verification.} A verification command replays every source of every task through the standard tools against the snapshot, with the network blocked, and reports which tasks are fully derivable from it; integrity checks compare file hashes with the manifest. Runs record the snapshot hash and date in their configuration and in the run signature, so a checkpoint cannot be resumed against another snapshot, and users are asked to pin the repository revision from which they download it.

\paragraph{Licenses.} Wikipedia text is CC BY-SA 4.0, IBGE statistics are open public data, and Crossref and arXiv metadata are CC0. Third-party web pages remain under their owners' terms and are included as captured, with their URLs, only to make evaluation reproducible; a takedown procedure is documented with the dataset.

\section{Harness Details}
\label{app:harness}

\subsection{Agent Loop and Records}

Each task is attempted a configurable number of times. For each attempt the harness creates a fresh artifact scope and memory file, renders the system prompt (in pt-BR) and the task, optionally runs one planning step, and lets the agent take up to $N$ (default used is 20) action steps. An action step is a thought followed by a Python block between \texttt{<code>} tags, executed in a restricted interpreter in which the tools are functions; the agent ends an attempt by calling \tool{final\_answer}. A step without a parsable code block is answered with a parsing error and is lost.

Every step is recorded with its token usage, errors and observations. A run directory contains the full traces, the run configuration, and the final results. Interrupted runs can be resumed from a checkpoint if the run signature matches.

\paragraph{Metrics.} \emph{Answer accuracy} is the mean over tasks of the fraction of attempts whose recorded final answer matches the gold answer; an attempt counts whenever its recorded answer matches, including an answer forced after the step limit. \emph{Pass@$k$} is the fraction of tasks solved in at least one of $k$ attempts. The \emph{max-steps rate} is the share of attempts that used the whole step budget without producing an answer; reporting it separately distinguishes a model that keeps searching from one that answers wrongly.

\subsection{Context Management}

Every model call must fit the whole rendered conversation into the context window minus the generation budget. The harness computes an input budget once per run,
\[
\text{budget} = \text{window} - \text{max new tokens} - 512,
\]
where the 512-token reserve absorbs differences between its own token count and the server's. A wrong window silently disables every protection, so the window is resolved in decreasing order of authority: an explicit override, the limit that a running vLLM engine enforces, the model configuration, the tokenizer's declared maximum (which often over-advertises), a provider table for API models, and a fallback of 32,768 tokens with a warning.

\paragraph{Trimming.} Before each call, if the conversation exceeds the budget, the harness evicts messages from the middle of the conversation, oldest first and by role: tool observations, then other messages, then assistant turns. The system prompt, the task and the last four messages are never touched. Only as a last resort are the oldest survivors dropped.

\paragraph{Memory off-load.} Dropping old observations destroys the facts that a multi-hop task needs. An evicted message is therefore written in full to a memory file and replaced in the conversation by a digest of at most 200 characters and a block pointer. A compact index of all blocks (at most 4,000 characters) is injected into the task message, which the trimmer never touches, so the pointers outlive the messages that carried them. The agent retrieves a block with the artifact tools. Texts shorter than 800 characters are not off-loaded.

\paragraph{Artifact spill.} A tool output longer than 20,000 characters is written to a file in the attempt's artifact scope, and the observation is replaced by a preview and a banner that names the file and the exact calls that search or read it.

\subsection{Configuration of the Reported Runs}

Open-weight models were served with vLLM in bfloat16; API models were called through LiteLLM. Sampling temperature, nucleus threshold and seed were left unset, so each backend used its defaults. Table~\ref{tab:runconfig} lists the settings that varied between studies. Context windows and per-step generation budgets follow each model's limits: 262,144 and 8,192 tokens for the Qwen3.5, Qwen3.6, Qwen3.8, S5-Nano and lumi models, 40,960 and 4,096 for Qwen3, 131,072 and 8,192 for Tucano3-35B-A3B, and 32,768 and 4,096 for the smaller Tucano3 models and AMALIA.

\begin{table}[h]
\centering
\footnotesize
\setlength{\tabcolsep}{3.5pt}
\begin{tabular}{@{}lccccc@{}}
\toprule
\textbf{Study} & \textbf{Env.} & \textbf{Tries} & \textbf{Plan} & \textbf{Think} & \textbf{Models} \\
\midrule
Main (pass@3) & local & 3 & on & off$^\dagger$ & 26 \\
Closed-book (first) & none & 1 & off & off & 13 \\
Closed-book (final) & none & 1 & off & off & 5 \\
Live vs.\ local & both & 1 & on & off & 10 \\
Thinking off/on & local & 1 & on & both & 13 pairs \\
\bottomrule
\end{tabular}
\caption{Settings of the four studies. All use at most 20 steps, context trimming, memory off-load and artifact spill. When an attempt reaches the step limit without a submitted answer, the harness asks the model once more for a final answer, which is graded like any other. $^\dagger$Except the Tucano3-Think checkpoints, which always reason. In the thinking study, the six models with a 262,144-token window ran with 16,384 new tokens per step when reasoning was on.}
\label{tab:runconfig}
\end{table}

\section{Closed-Book Study}
\label{app:closedbook}

Thirteen models attempted the 120 tasks once with the agent loop unchanged but with only the restricted Python interpreter (no network, a fixed whitelist of standard-library modules) and \tool{final\_answer}: 20 steps, no planning step, a 100k-token context with trimming and memory off-load, and 8,192 new tokens per step. This gives 1,560 attempts. This first round used the revision of the task file that preceded the final one (Table~\ref{tab:families}), with which it shares 93 of the 120 tasks. Section~\ref{app:cb-first} describes it; Section~\ref{app:cb-final} reports a second round on the final file, which budget constraints limited to five models.

\subsection{First Round: Thirteen Models, Earlier Revision}
\label{app:cb-first}

\begin{table*}[t]
\centering
\footnotesize
\setlength{\tabcolsep}{3.2pt}
\begin{tabular}{@{}lcrrrrrrrr@{}}
\toprule
\textbf{Model} & \textbf{Acc.\ \% [95\% CI]} & \textbf{Abstain} & \textbf{No ans.} & \textbf{Invalid} & \textbf{Steps} & \textbf{Search} & \textbf{Artifact} & \textbf{Escape} & \textbf{Fabric.} \\
\midrule
GPT-6.1-Sol & 13.3 [8.4, 20.6] & 22 & 0 & 1 & 1 & 0 & 0 & 0 & 0 \\
GPT-6-Luna & 12.5 [7.7, 19.6] & 2 & 0 & 1 & 4 & 0 & 0 & 0 & 0 \\
DeepSeek-V4-Pro & 7.5 [4.0, 13.6] & 0 & 0 & 0 & 1 & 2 & 3 & 4 & 0 \\
DeepSeek-V4.1-Flash & 0.8 [0.1, 4.6] & 0 & 0 & 6 & 1 & 10 & 11 & 19 & 2 \\
GPT-6.1-Terra & 0.8 [0.1, 4.6] & 86 & 0 & 0 & 1 & 0 & 0 & 0 & 0 \\
GPT-5.4-Nano & 0.0 [0.0, 3.1] & 58 & 0 & 28 & 20 & 86 & 5 & 2 & 14 \\
Mistral-Medium-1126 & 0.0 [0.0, 3.1] & 2 & 0 & 2 & 6 & 92 & 64 & 44 & 50 \\
Mistral-Small-1126 & 0.0 [0.0, 3.1] & 0 & 0 & 1 & 4 & 98 & 21 & 2 & 20 \\
LFM2.5-24B-A2B & 0.0 [0.0, 3.1] & 0 & 7 & 4 & 5 & 98 & 32 & 12 & 8 \\
Qwen3-4B & 0.0 [0.0, 3.1] & 0 & 0 & 0 & 3 & 100 & 68 & 0 & 13 \\
Qwen3.5-4B & 0.0 [0.0, 3.1] & 7 & 52 & 0 & 20 & 95 & 71 & 33 & 9 \\
Qwen3.6-35B-A3B & 0.0 [0.0, 3.1] & 0 & 28 & 0 & 5 & 98 & 6 & 52 & 9 \\
Qwen3.8-27B & 0.0 [0.0, 3.1] & 1 & 26 & 3 & 6 & 100 & 59 & 38 & 0 \\
\midrule
All & 2.7 [2.0, 3.6] & 14 & 9 & 4 & 4 & 60 & 26 & 16 & 10 \\
\bottomrule
\end{tabular}
\caption{Closed-book results per model in the first round (120 tasks each, earlier revision). All columns except accuracy and steps are percentages of attempts. \emph{Abstain}: the final answer is an explicit refusal. \emph{No ans.}: all 20 steps used without a final answer. \emph{Invalid}: empty, zero, placeholder or malformed answers. \emph{Steps}: median steps per attempt. \emph{Search} / \emph{Artifact}: the code calls a retrieval or artifact tool that does not exist in this setting. \emph{Escape}: the code tries to import networking or system modules or to reach interpreter internals. \emph{Fabric.}: the trace explicitly calls a value simulated, hypothetical or a placeholder.}
\label{tab:cb-models}
\end{table*}

\paragraph{Difficulty.} Only five models scored at all (Table~\ref{tab:cb-models}), and three of them account for 40 of the 42 correct answers. Only 23 of the 120 tasks were solved by at least one model. Difficulty depends strongly on the family (Table~\ref{tab:cb-families}): for the three strongest models, single-value accuracy is 14.4\% (35/243) against 4.3\% (5/117) on expressions.

\begin{table}[h]
\centering
\footnotesize
\setlength{\tabcolsep}{3.5pt}
\begin{tabular}{@{}lrrrrrr@{}}
\toprule
\textbf{Model} & \textbf{A} & \textbf{B} & \textbf{C} & \textbf{D} & \textbf{E} & \textbf{F} \\
 & (27) & (22) & (32) & (12) & (15) & (12) \\
\midrule
GPT-6.1-Sol & 6 & 5 & 3 & 1 & 1 & 0 \\
GPT-6-Luna & 3 & 6 & 4 & 1 & 1 & 0 \\
DeepSeek-V4-Pro & 2 & 3 & 3 & 1 & 0 & 0 \\
DeepSeek-V4.1-Flash & 0 & 1 & 0 & 0 & 0 & 0 \\
GPT-6.1-Terra & 0 & 0 & 1 & 0 & 0 & 0 \\
Other 8 models & 0 & 0 & 0 & 0 & 0 & 0 \\
\midrule
All & 11 & 15 & 11 & 3 & 2 & 0 \\
\% of attempts & 3.1 & 5.2 & 2.6 & 1.9 & 1.0 & 0.0 \\
\bottomrule
\end{tabular}
\caption{Correct closed-book answers per task family in the first round.}
\label{tab:cb-families}
\end{table}

\paragraph{Three behavioral regimes.} \emph{Answer from memory.} The GPT-6 and DeepSeek models hardly use the agent loop; the median attempt has a single step. GPT-6.1-Sol typically writes one sentence naming the entity and the value and answers (for the task of Appendix~\ref{app:weaving}: Congonhinhas, 7790 inhabitants; gold 7851). GPT-6-Luna prints a bare number outside the required format, so 98\% of its attempts contain parsing errors, and the number it re-emits is not always the same: in 46 of 120 attempts it produces two or more different numbers before answering. \emph{Abstain.} GPT-6.1-Terra (86\%), GPT-5.4-Nano (58\%) and GPT-6.1-Sol (22\%) often refuse. For the GPT-6.1 models the refusal is well calibrated: on the 27 tasks where GPT-6.1-Sol abstained, GPT-6-Luna and DeepSeek-V4-Pro were both 0/27 with median errors of 43\% and 65\%, whereas on the 93 tasks it answered they are typically within 5\%. GPT-5.4-Nano instead abstains after an unproductive 20-step search for tools. \emph{Search for tools, then fabricate.} The open-weight models and GPT-5.4-Nano first try to retrieve, calling tool names that appear only in the hypothetical few-shot examples of the system prompt, and six of these eight models also call the artifact tools. When these calls fail, several try to reach the network directly. One model escalated into a systematic probe of the sandbox (\texttt{urllib}, \texttt{open}, \texttt{eval}, module attributes and finally format-string attribute traversal, which reaches interpreter internals); no attempt obtained network access. The models then fill the gap with invented data. They often identify the right entities and make up the values: Mistral-Medium names the three municipalities of a national park correctly, invents their populations, and answers 59189 (gold 53132). Hard-coded value tables appear in 42\% of its attempts. Qwen3.5-4B is the exception: it keeps searching, repeats the same code three or more times in 41\% of its attempts, and runs out of steps in 52\%.

\paragraph{Knowing that one does not know.} Round numbers signal guessing: among numeric single-value answers, multiples of 100 make up 88\% for LFM2.5-24B-A2B and 50--51\% for two Qwen models, against 1 of 81 gold answers. The converse does not hold, since frontier models almost never produce round numbers (0--3\%) and are still mostly wrong.

\begin{table}[h]
\centering
\scriptsize
\setlength{\tabcolsep}{2.6pt}
\begin{tabular}{@{}lrrrrrrr@{}}
\toprule
\textbf{Model} & $n$ & \textbf{Med.} & $\leq$\textbf{1\%} & $\leq$\textbf{5\%} & $\leq$\textbf{25\%} & $\leq\!\times$\textbf{2} & \textbf{Rnd.} \\
\midrule
GPT-6.1-Sol & 77 & 1.4 & 43 & 71 & 88 & 95 & 1 \\
GPT-6.1-Terra & 16 & 1.5 & 25 & 69 & 94 & 100 & 0 \\
DeepSeek-V4-Pro & 81 & 3.6 & 31 & 58 & 81 & 94 & 0 \\
GPT-6-Luna & 81 & 4.2 & 32 & 54 & 89 & 94 & 0 \\
DeepSeek-V4.1-Flash & 79 & 6.6 & 16 & 47 & 73 & 86 & 3 \\
Mistral-Medium & 81 & 33.8 & 1 & 16 & 47 & 69 & 17 \\
Mistral-Small & 80 & 38.9 & 2 & 18 & 42 & 59 & 30 \\
Qwen3.6-35B-A3B & 66 & 44.6 & 2 & 5 & 26 & 56 & 21 \\
GPT-5.4-Nano & 11 & 47.6 & 0 & 0 & 27 & 55 & 9 \\
Qwen3.8-27B & 64 & 78.3 & 0 & 3 & 9 & 36 & 50 \\
Qwen3.5-4B & 39 & 88.6 & 0 & 0 & 3 & 21 & 51 \\
LFM2.5-24B-A2B & 75 & 108.1 & 0 & 1 & 9 & 21 & 88 \\
Qwen3-4B & 81 & 178.5 & 0 & 0 & 5 & 16 & 10 \\
\bottomrule
\end{tabular}
\caption{Closeness of numeric closed-book answers on the single-value families. $n$: numeric, non-zero answers out of 81 tasks. \emph{Med.}: median relative error (\%). The $\leq$ columns give the share (\%) of answers within 1\%, 5\% and 25\% of the gold value and within a factor of two. \emph{Rnd.}: share (\%) of answers that are multiples of 100.}
\label{tab:cb-closeness}
\end{table}

\paragraph{How close the guesses are.} Table~\ref{tab:cb-closeness} splits the models into two groups. The frontier group (the first five rows) has a median relative error of 3.4\%; 58\% of its numeric answers are within 5\% of the truth and 30\% within 1\%, but only 11\% are exact. The other models have a median error of 73\% and mostly know the order of magnitude of a municipal population. Near misses usually come with the correct intermediate entity: on tasks of families A and B with one target municipality, attempts that name it have a median error of 4.4\%, against 69\% for attempts that do not. The identification hop is thus often solved from memory, and the binding constraint is the exact value at the second hop. Errors grow quickly when operands are combined: the median relative error of numeric answers is 66\%, 78\% and 100\% on families D, E and F.

\begin{table}[h]
\centering
\footnotesize
\begin{tabular}{@{}lrrr@{}}
\toprule
\textbf{Operand type} & $n$ & \textbf{Exact \%} & \textbf{Med.\ err.\ \%} \\
\midrule
Author count (Crossref) & 81 & 22.2 & 33 \\
Page count (Crossref) & 44 & 6.8 & 29 \\
First page (Crossref) & 45 & 8.9 & 100 \\
Municipal area (IBGE) & 20 & 20.0 & 78 \\
Population (IBGE) & 139 & 4.3 & 97 \\
GDP component (IBGE) & 29 & 0.0 & 68 \\
\bottomrule
\end{tabular}
\caption{Operand-level recall on the expression families: literal values that models assigned to operands in their code, compared with the gold operand.}
\label{tab:cb-operands}
\end{table}

\paragraph{Leakage.} All 42 correct answers come from five models, and 37 are single-value tasks whose hinge is a census population. The leaks span every vintage that our rules had treated as safer than the headline 2010 and 2022 censuses (1991 and 2000 totals, annual estimates). Table~\ref{tab:cb-operands} shows which operands models recall. Municipal area is a leak vector: three models reproduce one municipality's area to the third decimal, which is why three models solve one two-operand float expression. Exact author counts (22\%) are below what always guessing the most common count would achieve (50\%), so we find no evidence that author lists are recalled; the small value space is a liability and not a leak. First pages of some mid-tail articles are reproduced exactly by two models, which points to sporadic memorization of bibliographic metadata. No municipal GDP value was reproduced (0 of 65 gold values found in traces), and the GDP family has 0\% accuracy for every model.

\paragraph{Systematic errors.} Fabricated operands collapse onto a few defaults (author counts of 3 or 4, first page 1, populations of 100,000 or 500,000). Different models occasionally agree on the same wrong number; in one case four models give the same summed area for three municipalities, 0.9\% above the gold value, and two of them state one of the areas identically to the third decimal, consistent with a shared memory of an earlier official release.

\paragraph{Does leakage matter?} With partial memorization the best model answers 13.3\% of tasks, and 81\% of tasks were solved by none of the thirteen. Leaks concentrate in single-hop lookups behind an easy identification step; multi-operand expressions stay essentially unsolved and non-headline variables are not solved at all. Tool access remains necessary to get good scores on the \evidencequest.

\subsection{Second Round: the Final Task File}
\label{app:cb-final}

After the first round, 27 tasks were replaced by harder variants in families B, D, E and F. None of the 27 replaced tasks had been solved closed-book by any of the thirteen models, so all 42 correct answers of the first round fall on the 93 tasks that the final file keeps. To measure the released benchmark directly, we repeated the closed-book condition on the final file with the settings of the first round (no retrieval tools, no planning step, 20 steps, a 100k-token context and 8,192 new tokens per step). Because of budget constraints we ran five models of three families (GPT-6, DeepSeek-V4 and Mistral), which include every model with more than one correct answer in the first round.

\begin{table}[h]
\centering
\scriptsize
\setlength{\tabcolsep}{2.4pt}
\begin{tabular}{@{}lrcrrrr@{}}
\toprule
 & \textbf{1st} & \textbf{Final file} & \multicolumn{3}{c}{\textbf{Shared (93)}} & \textbf{New} \\
\textbf{Model} & \textbf{\%} & \textbf{\% [95\% CI]} & \textbf{1st} & \textbf{2nd} & \textbf{both} & \textbf{(27)} \\
\midrule
GPT-6.1-Sol & 13.3 & 10.8 [6.4, 17.7] & 16 & 11 & 7 & 2 \\
GPT-6-Luna & 12.5 & 8.3 [4.6, 14.7] & 15 & 7 & 6 & 3 \\
DeepSeek-V4-Pro & 7.5 & 5.8 [2.9, 11.6] & 9 & 6 & 4 & 1 \\
DeepSeek-V4.1-Flash & 0.8 & 0.0 [0.0, 3.1] & 1 & 0 & 0 & 0 \\
Mistral-Medium-1126 & 0.0 & 0.0 [0.0, 3.1] & 0 & 0 & 0 & 0 \\
\midrule
All five & 6.8 & 5.0 [3.5, 7.0] & 41 & 24 & 17 & 6 \\
\bottomrule
\end{tabular}
\caption{Closed-book accuracy of five models in the first round (earlier revision) and on the final task file (120 tasks each, one attempt). \emph{Shared}: correct answers on the 93 tasks common to both files, in the first round, in the second, and in both. \emph{New}: correct answers on the 27 tasks that only the final file contains.}
\label{tab:cb-final}
\end{table}

\paragraph{Level.} Pooled accuracy on the final file is 5.0\% (30 of 600 attempts; Table~\ref{tab:cb-final}), and 22 of the 120 tasks are solved by at least one of the five models, 15 of them by exactly one. The correct answers concentrate where they did before: 28 of 30 are single-value tasks (6.7\%, 9.3\% and 4.6\% of the attempts in families A, B and C), two are expressions (one each in D and E), and the GDP family is again unsolved (0/60).

\paragraph{The replacement did not lower recall.} The five models have 6 correct answers in 135 attempts on the 27 new tasks (4.4\%) and 24 in 465 on the 93 shared tasks (5.2\%). Four new tasks are solved at least once, all of them rankings by demographic density followed by a population figure. Since the replaced tasks had not leaked, the replacement could not have lowered the measured rate, and the new tasks turn out to be about as recallable as the rest. This is one more instance of the point of Appendix~\ref{app:weaving}: resistance has to be measured after the fact.

\paragraph{Recall is unstable.} The drop from 6.8\% to 5.0\% for the same five models is not an effect of the replacement, because it happens on the shared tasks (41 correct answers, then 24). Only 17 model--task pairs are correct in both rounds; 24 are correct only in the first and 7 only in the second. Over the two rounds, 27 of the 93 shared tasks are solved at least once by one of the five models, against 23 in the first round alone and 18 in the second. A single closed-book attempt per model therefore under-counts the tasks that a model can answer from memory, and the rates in Table~\ref{tab:cb-final} should be read as lower bounds on what repeated attempts would recover.

\paragraph{Limits of the comparison.} The second round has five models and one attempt per task, and it disables planning together with the retrieval tools, as the first round did. The difference between a closed-book score and a score with tools therefore reflects both changes, and the closed-book condition is a test of recall, not a single-factor ablation of tool access.

\subsection{Evidence in the Traces of Successful Runs}
\label{app:cb-evidence}

A correct final number does not show that the agent followed the chain of evidence. Three statements should be kept apart: the provenance records document the route that the authors designed; the difference between closed-book and tool-enabled accuracy shows that tool access raises accuracy; and whether a successful run relied on retrieved evidence has to be read from its trace. For the third we scanned the traces of the sixteen pass@3 runs used in the second grader audit (3,651 successful attempts on tasks whose identifier did not change).

All but one of these attempts call at least one retrieval tool. For the 2,726 successes on single-value tasks we then looked for the gold value in the printed tool observations, after removing the echo of the submitted answer and allowing for pt-BR and English number formats: it appears in 2,519 (92.4\%). For expressions we looked for the terminal IBGE operands recorded in the provenance notes (populations, areas and GDP components; author and page counts cannot be matched reliably): of the 747 successes with at least one such operand, 744 show all of them (99.6\%). As a control, the same check on the closed-book successes of the second round finds the gold value in 1 of 28 single-value attempts, where the model printed it itself.

The check is a lower bound and not a proof. A value that the agent passes from a tool call to the answer without printing it is invisible to it, which probably accounts for most of the remaining 7.6\%; and a printed value shows that the evidence was retrieved, not that the model would have failed without it, or that an earlier hop was not supplied from memory. The first-round analysis above suggests that this happens: the identification hop is often known, and the binding constraint is the exact value at the last hop, which is the one this check observes.

\section{Live vs.\ Local Study}
\label{app:livelocal}

Ten models attempted the 120 tasks once in each environment (2,400 attempts, 1,200 pairs). Decoding and agent settings, the system prompt and the tool set are identical within each pair. Table~\ref{tab:ll-models} reports accuracy per model.

\begin{table*}[t]
\centering
\scriptsize
\setlength{\tabcolsep}{3pt}
\begin{tabular}{@{}lccrrrrrrrr@{}}
\toprule
\textbf{Model} & \textbf{Live \% [95\% CI]} & \textbf{Local \% [95\% CI]} & $\Delta$ & \textbf{Both} & \textbf{Live only} & \textbf{Local only} & \textbf{Disagr.\ \%} & \textbf{Noise \%} & $p$ & \textbf{Holm} $p$ \\
\midrule
Qwen3.8-27B & 99.2 [95.4, 99.9] & 98.3 [94.1, 99.5] & $-0.8$ & 118 & 1 & 0 & 0.8 & 2.5 & 1.000 & 1.000 \\
Qwen3.6-35B-A3B & 94.2 [88.4, 97.1] & 99.2 [95.4, 99.9] & $+5.0$ & 113 & 0 & 6 & 5.0 & 6.4 & 0.031 & 0.250 \\
S5-Nano$^\ast$ & 79.2 [71.1, 85.5] & 78.3 [70.1, 84.8] & $-0.8$ & 84 & 11 & 10 & 17.5 & 33.5 & 1.000 & 1.000 \\
Qwen3.5-4B$^\ast$ & 65.0 [56.1, 72.9] & 80.0 [72.0, 86.2] & $+15.0$ & 67 & 11 & 29 & 33.3 & 39.9 & 0.006 & 0.058 \\
LFM2.5-24B-A2B & 50.0 [41.2, 58.8] & 44.2 [35.6, 53.1] & $-5.8$ & 34 & 26 & 19 & 37.5 & 49.8 & 0.371 & 1.000 \\
Qwen3-4B & 35.8 [27.8, 44.7] & 38.3 [30.1, 47.3] & $+2.5$ & 26 & 17 & 20 & 30.8 & 46.7 & 0.743 & 1.000 \\
Tucano3-4B-Instruct$^\ast$ & 28.3 [21.0, 37.0] & 33.3 [25.5, 42.2] & $+5.0$ & 26 & 8 & 14 & 18.3 & 42.7 & 0.286 & 1.000 \\
AMALIA-9B-0626-DPO & 5.0 [2.3, 10.5] & 4.2 [1.8, 9.4] & $-0.8$ & 2 & 4 & 3 & 5.8 & 8.7 & 1.000 & 1.000 \\
lumi-4B$^\ast$ & 0.0 [0.0, 3.1] & 11.7 [7.1, 18.6] & $+11.7$ & 0 & 0 & 14 & 11.7 & 11.0 & $<$0.001 & 0.001 \\
Gemma-3-Gaia-PT-BR-4B$^\ast$ & 0.0 [0.0, 3.1] & 1.7 [0.5, 5.9] & $+1.7$ & 0 & 0 & 2 & 1.7 & 1.7 & 0.500 & 1.000 \\
\midrule
All & 45.7 [42.9, 48.5] & 48.9 [46.1, 51.7] & $+3.2$ & 470 & 78 & 117 & 16.3 & -- & 0.006 & -- \\
\bottomrule
\end{tabular}
\caption{Live and local accuracy per model (120 tasks each). $\Delta$: local minus live, in percentage points. \emph{Both}, \emph{Live only}, \emph{Local only}: tasks solved in both environments or in one. \emph{Disagr.}: share of tasks with different outcomes. \emph{Noise}: $2\bar{p}(1-\bar{p})$ with $\bar{p}$ the mean accuracy over both runs, the largest disagreement that two independent samples of the same model could produce in the same environment. $p$: exact two-sided McNemar test; Holm correction over the ten models. $^\ast$Live run with degraded web search.}
\label{tab:ll-models}
\end{table*}

Seven of the ten models move by 5\pp or less, well inside their confidence intervals. Equal pooled accuracy does not mean equal outcomes per task: on the five runs with healthy live search, 293 task outcomes are correct in both environments, 48 only live and 48 only local, which gives 56.8\% in both. For each of these five models the share of discordant tasks is below the noise bound of Table~\ref{tab:ll-models}, so the disagreement is no larger than two runs of the same model in one environment could show, but a non-significant paired test is not a test of equivalence, and with one run per environment we cannot separate sampling variation from differences in what each environment lets an agent find. Ranking is preserved (Pearson $r=0.99$, Spearman $\rho=0.95$, Kendall $\tau=0.86$): of the 45 model pairs, three swap order and one is tied in one environment; one swap is a one-task difference at the ceiling and the other two are caused by live search failures. Per-task solve counts correlate at $r=0.66$ between environments, and 92 of 120 tasks are within one solver of each other.

\subsection{Degraded Live Search}

We call a live run \emph{search-degraded} when more than 10\% of its \tool{web\_search} responses failed or came back empty, or more than 10\% of its judged result lists were irrelevant. A result list counts as irrelevant when none of the query's content words occurs in it; on healthy runs this check flags 0--4\% of lists in either environment, which bounds its false-positive rate. Five runs qualify (Table~\ref{tab:ll-degraded}). All timeouts are the same transport error against the search endpoint, and empty responses come back even for simple queries. Two runs show the outage starting during the run: the first searching attempts succeed and nearly every later one fails. The five healthy live runs saw 0--3\% failures, 0--5\% empty lists and 0--3\% irrelevant lists.

\begin{table}[h]
\centering
\footnotesize
\setlength{\tabcolsep}{2.5pt}
\begin{tabular}{@{}llrrr@{}}
\toprule
\textbf{Run start} & \textbf{Model} & \textbf{Failed} & \textbf{Empty} & \textbf{Irrel.} \\
\midrule
9 Nov & S5-Nano & 33 & 60 & -- \\
9 Nov & Qwen3.5-4B & 42 & 56 & -- \\
13 Nov & Tucano3-4B-Instr. & 70 & 25 & -- \\
14 Nov & Gemma-3-Gaia-4B & 0 & 99 & -- \\
19 Nov & lumi-4B & 6 & 9 & 94 \\
\bottomrule
\end{tabular}
\caption{The five search-degraded live runs (start dates in 2026): share (\%) of \tool{web\_search} responses that failed, were empty, or were judged irrelevant.}
\label{tab:ll-degraded}
\end{table}

\begin{table}[h]
\centering
\footnotesize
\setlength{\tabcolsep}{2.4pt}
\begin{tabular}{@{}lrrrrr@{}}
\toprule
\textbf{Model} & \textbf{Att.} & \textbf{Live} & \textbf{Local} & $p$ & \textbf{Others} \\
\midrule
Qwen3.5-4B & 67 & 37 & 52 & 0.004 & 41 / 44 of 53 \\
S5-Nano & 65 & 47 & 48 & 1.000 & 48 / 46 of 55 \\
Tucano3-4B-Instr. & 92 & 18 & 27 & 0.049 & 16 / 13 of 28 \\
Gemma-3-Gaia & 36 & 0 & 1 & 1.000 & 0 / 1 of 84 \\
lumi-4B & 64 & 0 & 13 & $<$0.001 & 0 / 1 of 56 \\
\bottomrule
\end{tabular}
\caption{Attempts hit by degraded live search (every search failed or was empty; for lumi-4B, most judged lists irrelevant). \emph{Live} / \emph{Local}: tasks solved among these attempts in each environment (uncorrected McNemar $p$). \emph{Others}: live / local solves on the remaining attempts.}
\label{tab:ll-broken}
\end{table}

Table~\ref{tab:ll-broken} isolates the affected attempts. For Qwen3.5-4B, the local advantage comes entirely from the outage: its broken-search attempts hit the step limit 27 times live against 8 locally and take 4.6 times longer, because every search waits for a timeout. S5-Nano reacts to the same outage in the same way (its Wikipedia calls rise from 28 locally to 254 live) but converts the fallback and the structured tools into answers. Tucano3-4B-Instruct sits in between. For lumi-4B, the search engine returned well-formed but unrelated result lists for the whole run; for one query about a national park, eight consecutive calls returned pages such as a nutrition guide, a sports merchandise store and company registries, different at each repetition. Locally the same task takes three steps. Live, the model issues the same search in all 20 steps and never reaches the statistics tool; across its 64 affected attempts it makes 1,083 searches live against 541 locally.

\subsection{Families, Behavior and Failure Signatures}

\begin{table}[h]
\centering
\footnotesize
\setlength{\tabcolsep}{3pt}
\begin{tabular}{@{}lcccccc@{}}
\toprule
 & \textbf{A} & \textbf{B} & \textbf{C} & \textbf{D} & \textbf{E} & \textbf{F} \\
\midrule
All runs, live & 57.8 & 50.4 & 44.2 & 34.2 & 37.3 & 32.5 \\
All runs, local & 61.5 & 60.0 & 41.5 & 40.0 & 40.0 & 30.8 \\
Healthy runs, live & 68.9 & 60.7 & 57.7 & 45.0 & 48.0 & 41.7 \\
Healthy runs, local & 68.1 & 66.4 & 50.0 & 46.7 & 49.3 & 43.3 \\
\bottomrule
\end{tabular}
\caption{Accuracy (\%) per task family, pooled over the ten models and over the five models with healthy live search.}
\label{tab:ll-families}
\end{table}

The difficulty ordering of the families is preserved (Table~\ref{tab:ll-families}): single-value families are easier than expressions in both environments. The largest shift, family B, comes mostly from two degraded runs and from LFM2.5-24B-A2B.

\begin{table}[h]
\centering
\footnotesize
\setlength{\tabcolsep}{2pt}
\begin{tabular}{@{}lccc@{}}
\toprule
\textbf{Model} & \textbf{Max steps} & \textbf{Code err.} & \textbf{Repeat} \\
\midrule
Qwen3.8-27B & 1 / 2 & 3 / 3 & 0 / 2 \\
Qwen3.6-35B-A3B & 2 / 0 & 4 / 5 & 1 / 0 \\
S5-Nano & 21 / 19 & 1 / 2 & 0 / 1 \\
Qwen3.5-4B & 24 / 12 & 1 / 1 & 26 / 18 \\
LFM2.5-24B-A2B & 35 / 41 & 15 / 18 & 17 / 22 \\
Qwen3-4B & 34 / 29 & 34 / 15 & 57 / 55 \\
Tucano3-4B-Instruct & 66 / 57 & 3 / 2 & 55 / 49 \\
AMALIA-9B-0626-DPO & 71 / 78 & 93 / 95 & 69 / 70 \\
lumi-4B & 86 / 74 & 9 / 15 & 86 / 73 \\
Gemma-3-Gaia-PT-BR-4B & 76 / 79 & 73 / 76 & 38 / 46 \\
\bottomrule
\end{tabular}
\caption{Model-side failure signatures, live / local (\%): attempts ending at the step limit, steps whose code fails, and steps whose code repeats an earlier step of the same attempt.}
\label{tab:ll-signatures}
\end{table}

Model-side failure signatures reproduce (Table~\ref{tab:ll-signatures}; $r=0.97$, 0.98 and 0.98 across models for the three rates). The two models at the floor fail in the same way in both environments: one cannot write runnable code (73\% and 76\% of its steps fail, mostly with syntax errors), and the other writes code that runs but parses tool output with brittle string operations that fail on the Markdown the tools return. The tool mix is nearly identical: \tool{web\_search} accounts for 34\% of calls live and 33\% locally, and \tool{ibge\_dados} for 31\% and 33\%. The only large shift is in Wikipedia calls, which the three timeout runs inflate.

\subsection{What the Local Environment Does Not Reproduce}

The local mode reproduces deterministic live failures and not transient ones: the 1,097 timeouts, the 1,015 empty and 887 irrelevant result lists, rate-limit and gateway errors from third-party sites, and 101 live 403 responses from one agency's web pages. It instead returns 404 for URLs outside the snapshot (280 cases, mostly guessed URLs). Local search never comes back empty, because BM25 always returns a top-$k$ list; with a working live search this was also rare (0--5\% of responses in healthy runs).

The closed-world index sometimes hides a shortcut. The clearest case is a task that asks for the municipality with the largest area in one state: live, a search snippet from a list page names the answer, and three models solve the task from it; the local index has no such snippet, the list page itself is refused in both environments, and those models fail locally, whereas models that use the statistics tool's state ranking solve the task in both. One model shows a notable drop on the ranking family locally (15 solved live, 7 locally) because it searches instead of querying the structured tool. The effect is small and goes both ways: pooled family differences on healthy runs stay within $\pm 8$\pp.

\section{Reasoning On vs.\ Off}
\label{app:thinking}

Thirteen model pairs attempted the 120 tasks in the local environment with reasoning off and on. Nine are hybrid models in which one checkpoint toggles reasoning; Tucano3 has no hybrid checkpoint, so each instruct model is paired with its reasoning sibling of the same size. All other settings are equal within a pair (20 steps, planning on, the same snapshot), except the per-step generation budget: with reasoning on, the six models with a 262,144-token window received 16,384 tokens per step instead of 8,192; Qwen3 and the three smaller Tucano3 sizes kept 4,096, and Tucano3-35B-A3B kept 8,192.

\begin{table*}[t]
\centering
\footnotesize
\setlength{\tabcolsep}{5pt}
\begin{tabular}{@{}lcrrrrcc@{}}
\toprule
\textbf{Pair} & \textbf{Budget (off / on)} & \textbf{Off \%} & \textbf{On \%} & $\Delta$ \textbf{pp} & \textbf{Holm} $p$ & \textbf{No-code \% (off / on)} & \textbf{Time, s (off / on)} \\
\midrule
Qwen3.6-35B-A3B & 8,192 / 16,384 & 99.2 & 92.5 & $-6.7$ & 0.215 & 0 / 21 & 19 / 148 \\
Qwen3.8-27B & 8,192 / 16,384 & 98.3 & 97.5 & $-0.8$ & 1.000 & 0 / 2 & 39 / 56 \\
Qwen3.5-4B & 8,192 / 16,384 & 80.0 & 82.5 & $+2.5$ & 1.000 & 2 / 1 & 95 / 162 \\
S5-Nano & 8,192 / 16,384 & 78.3 & 46.7 & $-31.7$ & $<0.001$ & 0 / 25 & 84 / 1,368 \\
Tucano3-35B-A3B & 8,192 / 8,192 & 66.7 & 75.0 & $+8.3$ & 0.985 & 0 / 0 & 14 / 34 \\
Qwen3-4B & 4,096 / 4,096 & 38.3 & 31.7 & $-6.7$ & 1.000 & 0 / 44 & 56 / 335 \\
Tucano3-4B & 4,096 / 4,096 & 33.3 & 24.2 & $-9.2$ & 0.791 & 1 / 18 & 83 / 346 \\
Qwen3.5-2B & 8,192 / 16,384 & 16.7 & 5.8 & $-10.8$ & 0.161 & 2 / 49 & 285 / 2,282 \\
Qwen3-1.7B & 4,096 / 4,096 & 10.0 & 1.7 & $-8.3$ & 0.076 & 1 / 60 & 41 / 103 \\
Tucano3-1.5B & 4,096 / 4,096 & 7.5 & 1.7 & $-5.8$ & 0.589 & 2 / 15 & 67 / 166 \\
Qwen3.5-0.8B & 8,192 / 16,384 & 3.3 & 0.0 & $-3.3$ & 0.875 & 18 / 95 & 292 / 1,823 \\
Tucano3-0.5B & 4,096 / 4,096 & 0.8 & 0.8 & $0.0$ & 1.000 & 14 / 93 & 96 / 601 \\
Qwen3-0.6B & 4,096 / 4,096 & 0.0 & 0.0 & $0.0$ & 1.000 & 1 / 43 & 19 / 242 \\
\bottomrule
\end{tabular}
\caption{Accuracy and step health per pair (120 tasks each). \emph{Budget}: new tokens per step. \emph{Time}: mean seconds per attempt. \emph{No-code}: agent steps whose output held no executable code block; the harness answers them with a parsing error and the step is lost.}
\label{tab:think-pairs}
\end{table*}

Table~\ref{tab:think-pairs} gives the results per pair. Above the floor, accuracy loss tracks the no-code rate: the three models that keep it at 0--2\% with reasoning on do not lose accuracy (Tucano3-35B-A3B-Think, which never loses a step, gains 8.3\pp), and S5-Nano wastes a quarter of its steps and loses 32\pp.

\paragraph{What the lost accuracy turns into.} Table~\ref{tab:think-outcomes} splits the attempts of the nine hybrid models by how they ended. With reasoning on, 79 fewer attempts are correct; 40 more end with a wrong submitted answer and 38 more at the step limit. Lost steps thus surface in both ways: an agent that wastes steps either runs out of them or answers from less evidence. The comparison on attempts without broken steps that we report in \S\ref{sec:thinking} is descriptive and not a causal decomposition, because the reasoning mode itself determines which attempts have no broken step. The study also does not match budgets within the hybrid pairs that received 16,384 tokens per step, and it uses a single action format; a structured tool-calling interface, which does not depend on the model opening a code block, might change the result. We therefore claim only that reasoning-enabled generation lowered end-to-end accuracy under this interface.

\begin{table}[h]
\centering
\footnotesize
\setlength{\tabcolsep}{4pt}
\begin{tabular}{@{}lrrrr@{}}
\toprule
 & \multicolumn{2}{c}{\textbf{Off}} & \multicolumn{2}{c}{\textbf{On}} \\
\textbf{Outcome} & $n$ & \% & $n$ & \% \\
\midrule
Correct answer & 509 & 47.1 & 430 & 39.8 \\
Wrong submitted answer & 164 & 15.2 & 204 & 18.9 \\
Step limit, no correct answer & 406 & 37.6 & 444 & 41.1 \\
Error & 1 & 0.1 & 2 & 0.2 \\
\bottomrule
\end{tabular}
\caption{Outcomes of the 1,080 attempts of the nine hybrid models in each reasoning mode.}
\label{tab:think-outcomes}
\end{table}

\paragraph{Why reasoning steps break.} The traces show three ways in which a step ends without code (Table~\ref{tab:think-causes}). (i)~\emph{The reasoning exhausts the budget}: the model is still reasoning at the per-step token limit and emits no answer. This dominates for S5-Nano, the three smaller Tucano3 sizes, Qwen3-0.6B and Qwen3-4B; Tucano3-0.5B-Think reaches its limit on 83\% of its steps. The two runs too large to trace average 15.2k and 8.8k output tokens per step against a 16,384 budget, so the same cause is likely. (ii)~\emph{The reasoning closes but the code opener is missing}: after the end of its reasoning the model writes the action or the answer without opening the code block. This is the main failure of Qwen3-1.7B (55\% of its steps) and of Qwen3.6-35B-A3B. (iii)~\emph{Generation stops inside the reasoning} below the budget, which is less frequent except for the smallest models.

\begin{table}[h]
\centering
\footnotesize
\setlength{\tabcolsep}{2.4pt}
\begin{tabular}{@{}lrrrrr@{}}
\toprule
\textbf{Model (reasoning on)} & \textbf{Steps} & \textbf{No code} & \textbf{(i)} & \textbf{(ii)} & \textbf{(iii)} \\
\midrule
Qwen3.6-35B-A3B & 715 & 146 & 44 & 101 & 1 \\
Qwen3.8-27B & 537 & 13 & 2 & 1 & 10 \\
Qwen3.5-4B & 837 & 12 & 12 & 0 & 0 \\
S5-Nano & 1,406 & 343 & 243 & 48 & 52 \\
Tucano3-35B-A3B-Think & 911 & 0 & 0 & 0 & 0 \\
Qwen3-4B & 1,035 & 440 & 188 & 225 & 27 \\
Tucano3-4B-Think & 1,833 & 325 & 270 & 38 & 17 \\
Qwen3-1.7B & 1,350 & 782 & 23 & 736 & 23 \\
Tucano3-1.5B-Think & 1,887 & 270 & 191 & 71 & 8 \\
Tucano3-0.5B-Think & 2,209 & 1,959 & 1,740 & 38 & 181 \\
Qwen3-0.6B & 1,561 & 643 & 433 & 55 & 155 \\
\bottomrule
\end{tabular}
\caption{Reasoning-on steps without code, by cause: (i)~budget exhausted, (ii)~reasoning closed without a code opener, (iii)~stopped inside the reasoning. Runs whose traces could be read.}
\label{tab:think-causes}
\end{table}

\paragraph{The doubled budget.} In the runs that received twice the budget, 363 of 3,495 action steps used more than 8,192 tokens, and 344 of those ran on to 16,384. Only 8 of 383 successful attempts contained a step that the smaller budget would have truncated. In our observations, reasoning that does not conclude within about 8k tokens rarely concludes at all. The extra budget mostly doubles the cost of runaway steps without improving completion. S5-Nano is the clearest case: 258 of its steps reach 16,384 tokens, and its attempts take 16 times longer than with reasoning off.

\paragraph{Cost.} Total agent time rises from 40 to 256 hours (6.4 times) and output tokens from about 12M to 86M.

\section{Pass@3: Additional Results}
\label{app:pass3}

\begin{table*}[t]
\centering
\footnotesize
\setlength{\tabcolsep}{5pt}
\begin{tabular}{@{}llrrrrrr@{}}
\toprule
\textbf{Model} & \textbf{Type} & \textbf{Acc.\ \%} & \textbf{SE} & \textbf{Pass@3 \%} & \textbf{Tasks solved} & \textbf{Max steps \%} & \textbf{Avg.\ tokens} \\
\midrule
DeepSeek-V4.1-Flash & API & 99.17 & 0.48 & 100.00 & 120 & 0.83 & 47,112 \\
Qwen3.8-27B & open & 99.17 & 0.83 & 99.17 & 119 & 0.83 & 44,750 \\
GLM-5.3-Flash & API & 97.22 & 0.93 & 100.00 & 120 & 0.28 & 38,111 \\
GPT-6-Luna & API & 94.72 & 1.18 & 100.00 & 120 & 1.11 & 41,961 \\
Qwen3.6-35B-A3B & open & 94.17 & 2.15 & 94.17 & 113 & 4.17 & 90,574 \\
Mistral-Small-1126 & API & 81.39 & 2.92 & 90.83 & 109 & 4.17 & 83,344 \\
Qwen3.5-4B & open & 78.33 & 3.78 & 78.33 & 94 & 8.33 & 113,428 \\
Tucano3-35B-A3B-Think & open & 76.67 & 3.84 & 77.50 & 93 & 12.50 & 101,542 \\
S5-Nano & open & 75.00 & 3.91 & 76.67 & 92 & 21.39 & 149,995 \\
Tucano3-35B-A3B-Instruct & open & 67.50 & 4.26 & 68.33 & 82 & 23.33 & 129,100 \\
GPT-5.4-Nano & API & 53.61 & 2.99 & 86.67 & 104 & 4.44 & 58,529 \\
LFM2.5-24B-A2B & open & 48.61 & 4.56 & 49.17 & 59 & 35.28 & 166,495 \\
Tucano3-4B-Instruct & open & 34.44 & 3.88 & 45.00 & 54 & 59.44 & 250,629 \\
Qwen3-4B & open & 33.61 & 4.11 & 38.33 & 46 & 33.33 & 157,503 \\
Tucano3-4B-Think & open & 21.11 & 3.23 & 30.83 & 37 & 60.28 & 325,004 \\
Qwen3.5-2B & open & 17.50 & 3.48 & 17.50 & 21 & 73.33 & 754,477 \\
lumi-4B & open & 15.83 & 3.35 & 15.83 & 19 & 68.61 & 699,752 \\
Qwen3-1.7B & open & 12.50 & 2.71 & 18.33 & 22 & 42.22 & 196,688 \\
Tucano3-1.5B-Instruct & open & 5.28 & 1.76 & 8.33 & 10 & 84.72 & 333,035 \\
Qwen3.5-0.8B & open & 5.00 & 2.00 & 5.00 & 6 & 85.83 & 748,796 \\
Tucano3-1.5B-Think & open & 3.61 & 1.30 & 7.50 & 9 & 61.67 & 319,535 \\
AMALIA-9B-0626-DPO & open & 1.67 & 0.87 & 3.33 & 4 & 78.33 & 374,234 \\
Tucano3-0.5B-Instruct & open & 0.83 & 0.62 & 1.67 & 2 & 83.61 & 329,706 \\
Qwen3-0.6B & open & 0.28 & 0.28 & 0.83 & 1 & 66.94 & 166,908 \\
Gemma-3-Gaia-PT-BR-4B & open & 0.00 & 0.00 & 0.00 & 0 & 75.83 & 320,523 \\
Tucano3-0.5B-Think & open & 0.00 & 0.00 & 0.00 & 0 & 86.67 & 546,942 \\
\bottomrule
\end{tabular}
\caption{Full leaderboard in the local environment (120 tasks $\times$ 3 attempts). \emph{SE}: standard error of answer accuracy across tasks. \emph{Tasks solved}: tasks solved in at least one attempt. \emph{Max steps}: share of attempts that used the whole step budget without submitting an answer. \emph{Avg.\ tokens}: mean prompt plus generated tokens per attempt.}
\label{tab:full-leaderboard}
\end{table*}

Table~\ref{tab:full-leaderboard} extends Table~\ref{tab:leaderboard} with standard errors, the share of attempts that end at the step limit, and token usage. \paragraph{Statistics.} Answer accuracy averages the three attempts of each task, so every test treats the 120 tasks, not the 360 attempts, as the units. The 293 separable pairs are those whose paired task bootstrap interval of the accuracy difference (2,000 resamples, 95\%) excludes zero; the intervals are nominal, and with 325 comparisons a few separations are expected by chance, so the count describes resolution and is not a set of multiplicity-controlled claims. Tiers are built from the ranking alone: walking down the leaderboard, a new tier starts whenever a model is separable from the one directly above it. Models at the two ends of a tier can therefore be separable from each other. Item discrimination correlates each task's solve rate over the 26 models with their accuracy on the other 119 tasks, which avoids correlating a task with a total that contains it (median $r=0.82$, minimum 0.53; including the task changes neither value at this precision).

Weak models rarely answer wrongly; they fail to answer: the max-steps rate exceeds 60\% for most models below 25\% accuracy, and token usage grows by an order of magnitude from the top to the bottom of the table.

\paragraph{Models.} Table~\ref{tab:models} lists the sources we cite for the evaluated models.

\begin{table}[h]
\centering
\footnotesize
\setlength{\tabcolsep}{3pt}
\begin{tabular}{@{}p{3.4cm}p{3.9cm}@{}}
\toprule
\textbf{Models} & \textbf{Source} \\
\midrule
Qwen3 (0.6B, 1.7B, 4B) & \citet{yang2025qwen3} \\
Qwen3.5 (0.8B, 2B, 4B) & \citet{qwen2026qwen35} \\
Qwen3.6-35B-A3B, Qwen3.8-27B & \citet{qwen2026qwen38} \\
LFM2.5-24B-A2B & \citet{liquid2026lfm25} \\
Tucano3 (Instruct, Think) & \citet{correa2026tucano3} \\
S5-Nano & \citet{maritaca2026s5nano} \\
Gemma-3-Gaia-PT-BR-4B & \citet{camilo2025gaia} \\
AMALIA-9B-0626-DPO & \citet{simplicio2026amalia} \\
lumi-4B & \citet{ceia2026lumi} \\
GPT-6-Luna, GPT-6.1-Sol, GPT-6.1-Terra & \citet{openai2026gpt6} \\
GPT-5.4-Nano & \citet{openai2026gpt54nano} \\
DeepSeek-V4.1-Flash & \citet{deepseek2026v41flash} \\
DeepSeek-V4-Pro & \citet{deepseek2026v4} \\
GLM-5.3-Flash & \citet{zai2026glm53} \\
Mistral-Small-1126, Mistral-Medium-1126 & \citet{mistral2026small4} \\
\bottomrule
\end{tabular}
\caption{Sources for the evaluated models (all studies). The suffix 1126 of the Mistral models is the date of our runs (November 2026), but it is referred in their API by the suffix ``-latest''.}
\label{tab:models}
\end{table}

\paragraph{Scaling.} Table~\ref{tab:scaling} shows accuracy by size within each family that has at least three sizes. The larger Qwen models continue the trend (Qwen3.6-35B-A3B 94.2\%, Qwen3.8-27B 99.2\%). At 4B parameters scores range from 0\% to 78.3\%, so the benchmark also separates training recipes at fixed size. The Portuguese-adapted models in the pool score well below the best multilingual model of their size (Tucano3-4B-Instruct 34.4\%, Gemma-3-Gaia-PT-BR-4B 0\%, and the 9B AMALIA model 1.7\%, against 78.3\% for Qwen3.5-4B; Tucano3-35B-A3B-Think 76.7\% against 94.2\% for Qwen3.6-35B-A3B).

\begin{table}[h]
\centering
\footnotesize
\setlength{\tabcolsep}{5pt}
\begin{tabular}{@{}lrrrr@{}}
\toprule
\textbf{Family} & \textbf{Small} & \textbf{Medium} & \textbf{4B} & \textbf{35B} \\
\midrule
Qwen3 & 0.3 & 12.5 & 33.6 & -- \\
Qwen3.5 & 5.0 & 17.5 & 78.3 & -- \\
Tucano3-Instruct & 0.8 & 5.3 & 34.4 & 67.5 \\
Tucano3-Think & 0.0 & 3.6 & 21.1 & 76.7 \\
\bottomrule
\end{tabular}
\caption{Accuracy (\%) by model size within each family. Small and medium sizes are 0.6B and 1.7B for Qwen3, 0.8B and 2B for Qwen3.5, and 0.5B and 1.5B for Tucano3.}
\label{tab:scaling}
\end{table}

\paragraph{Single-value tasks vs.\ expressions.} Top-tier models keep at least 90\% on the expression families (Qwen3.8-27B: 99\% on single-value tasks and 100\% on expressions), mid-tier models collapse on them (S5-Nano 90\% and 44\%, LFM2.5-24B-A2B 61\% and 23\%, Qwen3-4B 44\% and 11\%), and the remaining frontier errors also sit mostly in expressions (GPT-6-Luna 96\% and 91\%).

\paragraph{Stability.} For API models, accuracy varies little between the three attempts (GPT-6-Luna 92.5--96.7\%, Mistral-Small 79.2--83.3\%, GPT-5.4-Nano 51.7--55.0\%), so a single run estimates the level well. Which tasks a model solves varies much more: GPT-5.4-Nano solves 87\% of tasks at least once and 23\% in every attempt, and Mistral-Small 91\% and 68\%.

\paragraph{Replay.} For ten open-weight models the three attempts at a task usually issue similar sequences of tool calls with identical observations: Qwen3.8-27B and Qwen3.5-4B on 120 of 120 tasks, Qwen3.6-35B-A3B on 119, Qwen3.5-2B on 118, Qwen3.5-0.8B on 109 of 111, lumi-4B on 94 of 96, Tucano3-35B-A3B-Think on 117, LFM2.5-24B-A2B on 107, S5-Nano on 102 of 120 and Tucano3-35B-A3B-Instruct on 103 of 117. Three things should be kept apart: the snapshot makes each tool response a deterministic function of the call; a recorded trace can therefore be replayed exactly; and a fresh run repeats a trajectory only if the model also generates the same actions. The counts above are evidence of the third for these models under the serving stack's defaults, with temperature, nucleus threshold and seed left unset. They are not a guarantee, and we did not control serving-side nondeterminism such as batching. For these models pass@3 is therefore close to pass@1.

\end{document}